\pdfoutput=1
\documentclass[conference]{IEEEtran}
\usepackage{amsmath}
\usepackage[T1]{fontenc}
\usepackage{newtxtext,newtxmath}
\usepackage[numbers,sort&compress]{natbib}
\usepackage{graphicx}
\usepackage{booktabs}
\usepackage{xcolor}
\usepackage{array}
\usepackage{multirow}
\usepackage{tikz}
\usetikzlibrary{arrows.meta,positioning,calc}
\usepackage[bookmarks=true,hidelinks]{hyperref}

\hypersetup{
  pdftitle={PhAIL: Real-Robot Policy Benchmarking from First Principles},
  pdfauthor={Sergey Arkhangelskiy, Dmitry Matov, Vladimir Yakunin, and Alexander Sobol}
}

\makeatletter
\renewcommand{\thesection}{\arabic{section}}
\renewcommand{\thesubsection}{\thesection.\arabic{subsection}}
\def\@seccntformat#1{\csname the#1\endcsname.\quad}
\def\section{\@startsection{section}{1}{\z@}{1.8ex plus 1.0ex minus 0.4ex}{0.8ex plus 0.4ex}{\normalfont\large\bfseries}}
\def\subsection{\@startsection{subsection}{2}{\z@}{1.4ex plus 0.8ex minus 0.3ex}{0.5ex plus 0.3ex}{\normalfont\normalsize\bfseries}}
\renewcommand{\thetable}{\arabic{table}}
\def\fnum@table{\textbf{Table~\thetable}}
\def\fnum@figure{\textbf{Fig.~\thefigure}}
\long\def\@makecaption#1#2{%
\ifx\@captype\@IEEEtablestring%
\footnotesize\begin{center}{\normalfont\footnotesize #1.~#2}\end{center}%
\@IEEEtablecaptionsepspace
\else
\@IEEEfigurecaptionsepspace
\setbox\@tempboxa\hbox{\normalfont\footnotesize {#1.}~~ #2}%
\ifdim \wd\@tempboxa >\hsize%
\setbox\@tempboxa\hbox{\normalfont\footnotesize {#1.}~~ }%
\parbox[t]{\hsize}{\normalfont\footnotesize \noindent\unhbox\@tempboxa#2}%
\else%
\hbox to\hsize{\normalfont\footnotesize\hfil\box\@tempboxa\hfil}%
\fi\fi}
\let\inputrows\@@input
\makeatother

\newif\ifanon
\anonfalse
\newcounter{prop}
\newcommand{\des}[1]{\textbf{D#1}}
\newcommand{\logit}{\operatorname{logit}}

\begin{document}

\title{PhAIL: Real-Robot Policy Benchmarking\\from First Principles}
\author{\IEEEauthorblockN{Sergey Arkhangelskiy, Dmitry Matov, Vladimir Yakunin, and Alexander Sobol}
\IEEEauthorblockA{Positronic Robotics\\
{\small Physical AI Leaderboard, Videos \& Replays: \href{https://phail.ai}{\texttt{https://phail.ai}} \quad$\cdot$\quad Correspondence: \href{mailto:s@positronic.ro}{\texttt{s@positronic.ro}}}}}
\maketitle

\begin{abstract}
Benchmarking physical AI across fast reactive policies, slow-thinking language models, and human teleoperators faces a practical trilemma: fixed task suites require re-running every prior model when tasks are added, pairwise arenas discard tied runs and output shifting Elo scores instead of task completion rates, and raw averages confound policy skill with lucky task or session draws.
We address this from first principles with a closed-loop real-robot benchmarking framework, deployed as PhAIL (\href{https://phail.ai}{\textnormal{\texttt{phail.ai}}}).
By running multi-policy batches on shared tabletop setups, an $L_2$-regularized additive log-odds model separates policy capability from task complexity and session variation, producing calibrated completion rates and 95\% confidence intervals across sparse, unequal runs---even when policies specialize across skills.
Using those uncertainty estimates, an active scheduler selects which task and policy subset to run next by maximizing expected information gained per minute of lab time, automatically pairing new models and unseen tasks with fast calibrated reference policies (\emph{anchors}).
Validated on a $10{,}000$-run simulation bank and deployed across $3{,}800$ physical trials on 289 DROID tasks, PhAIL places eight robot policies, four zero-shot large language models, and human teleoperation (95.6\%) on one completion scale.
Video- and world-action models (61--68\%) outperform standard vision-language-action policies (37--52\%) across every skill family, and zero-shot OpenAI GPT-6.2 Astra leads autonomous models at 81.1\%, yet every autonomous paradigm stays at or below 37\% on multi-step tasks.
Meanwhile, public simulator leaderboards correlate weakly with physical rankings (Kendall $\tau = 0.42$--$0.50$), underscoring why continuous real-robot evaluation is essential.
\end{abstract}

\IEEEpeerreviewmaketitle

% =====================================================================================================================
\section{Introduction}

Physical AI is advancing along very different engineering paths at once: 20\,Hz vision-language-action (VLA) networks, video- and world-action models pretrained on spatiotemporal dynamics, and general-purpose large language models (LLMs) that pause for several seconds per step to reason over camera images.
How should an engineering team evaluate all of these paradigms---alongside human teleoperation---on one lasting physical scale?
Simulators are fast and useful for controlled algorithm checks, yet general-purpose simulator leaderboards scramble real-robot rankings, especially when simulators keep stepping physics forward while a slow model waits on reasoning calls (Sec.~\ref{sec:res_sim2real}).
Measuring real capability therefore requires continuous testing on physical robots.
Scaling beyond narrow single-skill setups~\cite{arkhangelskiy2026phail} to hundreds of everyday tasks immediately hits three operational constraints: robot hours are scarce, tabletop conditions drift from day to day, and nobody can afford to run a complete policy-by-task matrix every time a new checkpoint or task arrives.

\begin{figure*}[t]
\centering
\input{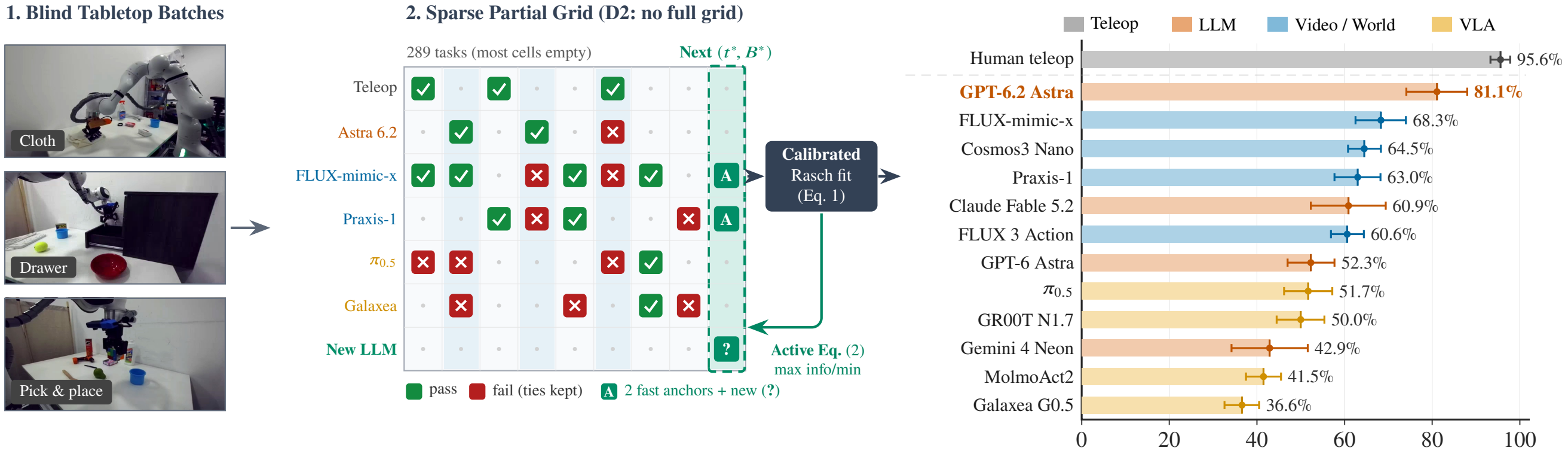}
\caption{\textbf{Closed-loop physical benchmark and DROID leaderboard.} \textbf{(a)} Operators prepare tabletop scenes from the DROID catalog across cloth, articulated joints, and object manipulation while the orchestrator runs randomized policy subsets blind to identity. \textbf{(b)} Multi-policy scene batches populate a sparse partial grid, keeping tied passes and fails without requiring a full matrix. An $L_2$ additive log-odds (Rasch) fit (Eq.~\ref{eq:rasch}) separates policy skill, task difficulty, and setup offsets. Active scheduling (Eq.~\ref{eq:active}) then selects the next task and policy subset $(t^*, B^*)$ maximizing information per minute, pairing new models with fast calibrated reference policies (\emph{anchors}). \textbf{(c)} Calibrated completion rates within 240\,s across 266 tested live DROID tasks (289 in catalog) on PhAIL (\href{https://phail.ai}{phail.ai}).}
\label{fig:hero}
\end{figure*}

Existing real-robot benchmarks choose their protocols largely by habit, and each convention breaks under these constraints:
\begin{itemize}
\item \emph{Fixed task suites}~\cite{khazatsky2024droid,zhou2025autoeval,robolab} report a clear task completion rate where human teleoperation anchors the ceiling. Yet running a full policy-by-task grid forces labs into tiny 5--25 task lists that miss broad manipulation skills, and adding tasks later invalidates old scores unless every prior policy is re-run.
\item \emph{Pairwise arenas}~\cite{atreya2025roboarena,robocolosseum,chiang2024chatbot} accept new models without a full grid, yet restrict each prepared scene to two policies and discard tied runs in Bradley--Terry (BT) ranking. Because many tasks are easy or hard for both policies, ${\sim}75\%$ of pairs in our robot logs tie ($1$--$1$ or $0$--$0$). Arenas also output pool-relative Elo scores that drift as entrants join, giving no physical completion rate comparable to human teleoperation.
\item \emph{Sequential tests and plain averages.} Early-stopping comparison tests sharpen head-to-head calls on fixed pools~\cite{step,anyrank2026}, and plain pass rates allow partial coverage, yet unadjusted averages mix policy skill with the luck of which tasks and sessions a policy happened to draw~\cite{robocolosseum,scaleevals2026}.
\end{itemize}
\noindent Moreover, none of these conventions answers what a live lab orchestrator must decide before every setup: \emph{given the runs collected so far, which task should the operator prepare next, and which policies should run on it?}

Instead of patching one of these conventions, we formulate a living real-robot benchmark from first principles as a single estimation and experimental-design loop (Sec.~\ref{sec:method}; Fig.~\ref{fig:hero}a--b).
We write down three practical requirements: a physical task-completion scale shared with human teleoperation (\des{1}), flexible partial-grid coverage with append-only growth---never requiring a full policy-by-task matrix (\des{2})---and fair comparison across unequal tasks and day-to-day setup shifts (\des{3}).
To compare $K$ policies tested on different subsets of $|C|$ tasks across days, we run double-blind, order-randomized multi-policy batches on shared tabletop setups.
An additive log-odds (Rasch) model~\cite{rasch1960} decomposes each outcome into policy capability, task complexity, and that setup's session offset.
We place zero-mean Gaussian ($L_2$) priors on all three terms and integrate each batch's likelihood over its 1D setup offset.
Empirical Bayes---maximizing the marginal likelihood of the run log---then learns all three variance scales automatically on one CPU core, while a fast inner-loop approximation powers real-time scheduling.
Proposition~\ref{prop:design} shows how \des{1}--\des{3}, under a single-capability separation assumption, fix this protocol and additive logistic model up to three open choices: prior shape, next-batch scheduling, and physical scope $(C, T)$.
Proposition~\ref{prop:opt} proves that our estimator recovers exact catalog completion rates across any sparse, connected set of runs---and even when policies specialize across skills on uniform task draws.

Because \des{2} removes any full-grid requirement, every new tabletop setup leaves the choice of task and policy subset free.
Using measured scene-setup and episode durations, our scheduler scores candidate batches from the fitted uncertainty estimates by expected information gained per minute of wall-clock lab time~\cite{lindley1956,mackay1992,anwar2025} (Sec.~\ref{sec:method_sched}).
Without hand-coded warmup stages, one objective handles cold-start boards, calibrates unseen tasks using fast reactive pairs, runs brand-new policies solo on a few known tasks before co-running them with fast calibrated reference policies (\emph{anchors}), and balances task breadth against repeat calibration.
A closed-form square-root rule explains its anchor choices: co-run one to two fast reactive anchors for a fast entrant when scene setup takes about one episode, and two fast reactive anchors for a slow deliberative LLM.
The scheduler never spends minutes running another slow LLM just to calibrate a scene.

Before deploying on hardware, we verify every modeling and scheduling step where true reference rates are known, collecting a dense ${\sim}10{,}000$-run RoboLab simulation dataset~\cite{robolab} across nine policies and all 120 Franka tasks (Sec.~\ref{sec:sim}).
We then fix our physical scope to 289 word-for-word DROID instructions under a four-minute cap on Franka FR3 workstations~\cite{khazatsky2024droid} to launch PhAIL (\href{https://phail.ai}{\texttt{phail.ai}}; ${\sim}3{,}800$ judged trials across ${\sim}1{,}000$ multi-policy setups and 13 systems; Secs.~\ref{sec:protocol}--\ref{sec:results}).
On one four-minute physical scale (Fig.~\ref{fig:hero}c), human teleoperators complete 95.6\% (95\% CI {[93.3, 97.8]}) of tasks, and zero-shot OpenAI GPT-6.2 Astra leads autonomous systems at 81.1\% {[74.1, 88.0]} via strong single-step accuracy and fast 5.4\,s reasoning calls.
Video- and world-action models (60.6--68.3\%) beat dedicated VLAs (36.6--51.7\%) on every manipulation skill family, yet every autonomous paradigm stays at or below 37\% on multi-step horizons.
Meanwhile, simulator leaderboards correlate weakly with physical hardware: Kendall rank correlation is $\tau = 0.42$ on RoboLab's 3-run/task public board and $\tau = 0.50$ at 10 runs/task (where $1.0$ is identical rank order).
Our main contributions are:
\begin{enumerate}
\item \textbf{Closed-loop benchmark methodology:} derivations showing how \des{1}--\des{3} yield multi-batch additive log-odds (Rasch) estimation across sparse partial grids (Proposition~\ref{prop:design}) and why $L_2$ logistic cross-entropy stays accurate under skill specialization (Proposition~\ref{prop:opt}), paired with an information-per-minute batch scheduler and square-root anchor law (Sec.~\ref{sec:method}, Appendices~\ref{app:proofs}--\ref{app:sched});
\item \textbf{Complete ground-truth simulation audit:} controlled tests of specialization, prior/link choices, eight non-adaptive benchmark protocols, and online batch scheduling on a $9{,}960$-run, nine-policy RoboLab dataset ($120 \times 10$ per reactive policy; Sec.~\ref{sec:sim});
\item \textbf{Cross-paradigm physical benchmark:} a 13-system DROID evaluation spanning VLAs, video/world models, four zero-shot LLMs, and human teleoperation across skill families and time caps, paired with hardware audits and a nine-policy sim-to-real comparison (Secs.~\ref{sec:protocol}--\ref{sec:results}).
\end{enumerate}

% =====================================================================================================================
\section{Benchmark design from first principles}
\label{sec:method}

We want a benchmark that runs continuously across months on shared robot stations while models and tasks arrive asynchronously.
At every step, it must answer two practical questions: \emph{how reliable is each system across the full task catalog given sparse, unequal runs}, and \emph{which task and policy subset should run on the table next?}

\subsection{Three requirements for a living benchmark}
\label{sec:method_req}

\textbf{\des{1} Physical reliability scale.}
Tabletop tasks span incompatible continuous quantities---millimeters of grasp clearance, degrees of drawer opening, wiped area, or cloth folds.
What puts every task on one intuitive engineering unit---and what a user delegating physical work cares about---is whether the robot finishes the job within a reasonable time without human help~\cite[Sec.~3]{zhou2025autoeval}.
Every evaluated system---from 20\,Hz policies and slow-thinking LLMs to human teleoperation---must receive a pool-independent task completion probability within a stated wall-clock cap $T$.
This avoids side-by-side preference votes, drifting Elo scores~\cite{bradley1952rank}, and partial-credit contact rubrics~\cite{samejima1969,nscore} that reward touching an object without finishing the task (Sec.~\ref{sec:res_thinking}).

\textbf{\des{2} Flexible partial-grid coverage and append-only growth.}
On physical hardware, requiring a complete $K \times |C|$ policy-by-task grid is impractical: a slow zero-shot LLM taking four minutes per rollout may only afford 100 trials, a fast reactive model may run 500 trials, and brand-new checkpoints or newly sampled tasks start at zero runs.
The benchmark must work across \emph{any partial, unbalanced set of runs}, allowing whatever policy subset $B \subseteq \mathcal{P}$ fits the rig schedule (solo, pair, or multi-policy batch) rather than forcing all $K$ policies in lockstep or 1-on-1 arena pairs~\cite{scaleevals2026}.
New policies, follow-up batches, and new tasks must also append at any time without re-running older checkpoints (\emph{backfilling})~\cite[App.~B.6]{atreya2025roboarena}.

\textbf{\des{3} Fair comparison across unequal tasks and lab sessions.}
Because \des{2} lets systems run different subsets of tasks on different days, raw pass rates are confounded: a checkpoint tested on easy pick-and-place tasks in clean morning light looks stronger than one tested on cloth folding under afternoon glare or worn gripper pads.
The estimator and physical execution protocol must separate policy capability from task difficulty, day-to-day scene variation, and within-batch run-order bias (such as prop wear between the first and last policy on a scene)~\cite[Sec.~3.2.2]{robocolosseum}.

\begin{table}[t]
\centering
\caption{Three benchmark requirements, their design implications, and conventions that break them.}
\label{tab:desiderata}
\footnotesize
\setlength{\tabcolsep}{3.2pt}
\begin{tabular}{@{}>{\raggedright\arraybackslash}p{1.95cm}>{\raggedright\arraybackslash}p{2.95cm}>{\raggedright\arraybackslash}p{3.45cm}@{}}
\toprule
Requirement & Design implication & Conventions that break it \\
\midrule
\des{1} Reliability scale & Per-episode whole-task completion within cap & Pool-relative Elo/BT~\cite{atreya2025roboarena,robocolosseum}; partial-credit rubrics \\
\des{2} Partial grid \& growth & Sparse runs; any batch subset; zero backfills & Full-grid suites (lockstep, backfills)~\cite{robolab}; 1v1-only~\cite{atreya2025roboarena} \\
\des{3} Fair across draws & Task + batch calibration; blind runs & Raw averages; solo-only runs; dropped ties~\cite{kressgazit2024,robocolosseum} \\
\bottomrule
\end{tabular}
\end{table}

\subsection{Execution protocol, additive model, and calibrated estimation}
\label{sec:method_proto}

Fix the public catalog $C$ of $|C|$ tasks, episode time cap $T$, and growing pool $\mathcal{P}$ of $K = |\mathcal{P}|$ evaluated systems across $M$ physical scene setups.
In setup $m \in \{1, \dots, M\}$, an operator prepares props for task $t(m) \in C$, a chosen subset $B \subseteq \mathcal{P}$ executes back-to-back with prop resets between rollouts (\des{2}), and each rollout records whole-task completion $y_{pm} \in \{0, 1\}$ within $T$ seconds (\des{1}).

To compare $K$ systems across sparse, unequal subsets of tasks on one leaderboard (\des{2}), we start---as in educational testing~\cite{rasch1960}, where students also specialize across topics---by summarizing each system with one overall capability $\theta_p$ and each setup $m$ with one difficulty $d_m = b_{t(m)} + \delta_m + c$, combining inherent task complexity $b_{t(m)}$ and zero-mean setup offset $\delta_m$ around overall difficulty $c$.
Our single baseline modeling assumption (Rasch's separation principle~\cite{rasch1960,rasch1977}, relaxed in Proposition~\ref{prop:opt}) is that comparing systems on a shared setup does not depend on how hard that setup is, and measuring a setup's difficulty does not depend on which systems ran on it (proof in Appendix~\ref{app:prop1}):

\medskip
\noindent\refstepcounter{prop}\label{prop:design}\textbf{Proposition~\theprop} (\emph{Design fixed by \des{1}--\des{3} under single-skill separation}).
Under this separation assumption on binary outcomes $y_{pm} \in \{0, 1\}$ within $(C, T)$, satisfying \des{1}--\des{3} requires:
\begin{itemize}
\item \textbf{Blind, order-randomized multi-policy setups:} Because physical prop resets inside a batch cannot guarantee identical starting states, \des{3} requires policy-blind setup and grading plus uniformly randomized run order so within-batch reset drift cancels in expectation~\cite{fisher1935,kressgazit2024,trilbm2025}. Separating setup variance $s_{\text{batch}}^2$ and day-level session shifts from policy skill further requires overlapping multi-policy batches ($|B| \ge 2$ on shared scenes, linked across days via $b_t$, while still permitting solo runs on calibrated tasks).
\item \textbf{Additive logistic pass model:} Satisfying \des{1} requires modeling per-trial pass probability directly across all runs (unlike win-only Bradley--Terry fits, which cancel $d_m$ out and lose completion rates), and Rasch's separation theorem uniquely fixes the curve via $\sigma(x) = (1 + e^{-x})^{-1}$ to
\begin{equation}
P(y_{pm} = 1) = \sigma\big(\theta_p - b_{t(m)} - \delta_m - c\big),
\label{eq:rasch}
\end{equation}
where $1$ logit shifts a $50\%$ pass rate by ${\sim}23$ percentage points. Fitting all outcomes also retains the ${\sim}75\%$ of pairs that tie ($1$--$1$ or $0$--$0$), halving required rollouts over pairwise arenas (Sec.~\ref{sec:sim_passive}).
\item \textbf{Finite shrinkage priors:} On sparse partial grids (\des{2}), items at $0\%$, $100\%$, or zero runs have infinite or empty unpenalized log-odds, requiring finite-variance priors on $(\theta_p, b_t, \delta_m)$.
\end{itemize}
\noindent This leaves three practical choices open: the prior distribution shape (resolved below), which valid batch $(t, B)$ to schedule next (Sec.~\ref{sec:method_sched}), and the physical scope $(C, T)$ (Sec.~\ref{sec:protocol}).
\medskip

\textbf{Gaussian ($L_2$) Empirical Bayes and fast inner-loop solver.}
To fix the prior without hand-tuned constants, we leave $c$ unpenalized and place zero-mean Gaussian ($L_2$) priors on $\theta_p \sim \mathcal{N}(0, s_{\theta}^2)$, $b_t \sim \mathcal{N}(0, s_{\text{task}}^2)$, and $\delta_m \sim \mathcal{N}(0, s_{\text{batch}}^2)$ (Secs.~\ref{sec:sim_spec} and~\ref{sec:res_audit} show alternative prior shapes move scores by $<0.4$ points).
Because each setup offset $\delta_m$ appears only inside batch $m$, we integrate each batch's likelihood numerically over $\delta_m \sim \mathcal{N}(0, s_{\text{batch}}^2)$.
Maximizing the resulting marginal likelihood of the run log (Empirical Bayes) learns $(\hat{\theta}, \hat{c}, \hat{b})$ and all three variance scales $(s_{\theta}, s_{\text{task}}, s_{\text{batch}})$ in ${\sim}10$\,s on one CPU core (Appendix~\ref{app:prop2}).
Over the tested live tasks $C_{\text{seen}} \subseteq C$ (tasks with at least one recorded trial), we compute each cell's setup-averaged pass rate $\hat{q}_{pt} = \mathbb{E}_{\delta}[\sigma(\hat{\theta}_p - \hat{b}_t - \hat{c} - \delta)]$, keeping untested zero-run tasks outside the expectation until tested so queued tasks never shift existing scores.
A lightweight per-policy log-odds calibration step aligns each policy's average predictions with its anchor-adjusted observed pass rate, yielding $\hat{r}_{pt}$, catalog completion rate $R_p = \frac{1}{|C_{\text{seen}}|}\sum_{t \in C_{\text{seen}}}\hat{r}_{pt}$, and closed-form delta-method 95\% confidence intervals.
Inside real-time active-scheduling loops, plugging in a point estimate $\hat{\delta}_m$ per batch reduces each Newton step to an $O((K + |C|)^3)$ linear solve ($0.03$\,s on DROID, independent of batch count $M$), matching the exact fit within $0.4$ percentage points.

Just as students specialize across subjects, real robot policies specialize across skills---one checkpoint handles cloth well while another excels at drawers---violating a single capability score $\theta_p$.
Proposition~\ref{prop:opt} shows that $R_p$ recovers exact catalog rates across sparse partial grids under Eq.~\eqref{eq:rasch}, and still recovers exact overall rates even when that single-skill assumption fails under arbitrary specialization (proof in Appendix~\ref{app:prop2}):

\medskip
\noindent\refstepcounter{prop}\label{prop:opt}\textbf{Proposition~\theprop} (\emph{Sparse-grid recovery and specialization accuracy of $R_p$}). As total runs $N \to \infty$ at bounded batch size:
\begin{enumerate}
\item[(i)] \textbf{Sparse partial grids under Eq.~\eqref{eq:rasch}:} Most policy--task pairs do not need to be run. Along any schedule whose sampled $(p, t)$ links connect $\mathcal{P}$ and $C$ into a single graph (each sampled link receiving a positive fraction of runs), raw averages stay biased under uneven draws, whereas $R_p$ recovers each system's exact catalog completion rate for any $s_{\mathrm{batch}} \ge 0$.
\item[(ii)] \textbf{Arbitrary specialization:} Even if policies have arbitrary task-specific pass rates across $C$, under uniform random task draws per policy across independent batches (and positive variance scales), $R_p$ recovers each policy's exact mean completion rate across $C$ for any $s_{\mathrm{batch}} \ge 0$.
\end{enumerate}
\smallskip

Part~(ii) holds because setting the logistic cross-entropy gradient to zero forces each policy's average predicted pass probability across its tested tasks to match its observed pass rate (up to vanishing $O(1/N_p)$ prior shrinkage).
Alternative S-curve links such as probit or complementary log-log lack this conservation property, and our per-policy log-odds calibration step preserves the exact match when $s_{\text{batch}} > 0$ (Appendix~\ref{app:prop2}).
At $s_{\text{batch}} = 0$, the exact marginal estimator and the point-estimated $\hat{\delta}_m$ inner-loop solver coincide; for $s_{\text{batch}} > 0$, the inner-loop approximation trades a small $O(s_{\text{batch}}^2)$ offset for two orders of magnitude faster scheduling updates.
Meanwhile, shared task parameters $b_t$ remove finite-sample task-draw luck (verified in Sec.~\ref{sec:sim_spec}), and refitting Eq.~\eqref{eq:rasch} on individual task families exposes skill specialization directly (Table~\ref{tab:skills}).
\medskip

\subsection{Active scheduling: choosing the next task and batch}
\label{sec:method_sched}

Because \des{2} never requires filling a dense grid, before every setup the orchestrator can ask: \emph{which task $t \in C$ should the operator set up next, and which policy subset $B \subseteq \mathcal{P}$ gives the sharpest update per minute of wall-clock lab time?}
Given scene-setup duration $\tau_{\text{setup}}(t)$ and per-policy episode time $\tau_p$ (including resets), we pick the batch maximizing expected completion-rate MSE reduction per minute~\cite{lindley1956,mackay1992,anwar2025}:
\begin{equation}
(t^*, B^*) = \arg\max_{t \in C,\, B \subseteq \mathcal{P}} \frac{\Delta\mathrm{MSE}(t, B)}{\tau_{\text{setup}}(t) + \sum_{p \in B} \tau_p},
\label{eq:active}
\end{equation}
where $\Delta\mathrm{MSE}(t, B)$ combines expected reduction in Rasch completion-rate variance across $\mathcal{P}$ (evaluating skill uncertainty from collected trials without $L_2$ prior capping so all zero-run models start equally unknown) with finite-sample task-pool and specialization variance, evaluated in under a millisecond from the fitted covariance (Appendices~\ref{app:decomp}--\ref{app:mi}).

Equation~\eqref{eq:active} turns multi-policy batching into an automatic consequence of lab timing rather than a manual rule.
If a new policy fails solo on a task this afternoon, we cannot tell whether the policy is weak or camera glare made the setup hard.
Co-running fast, already calibrated reference policies (\emph{anchors}) near a 50\% pass rate in the same batch calibrates that scene on the spot.
Three practical behaviors emerge automatically (derived in Appendix~\ref{app:decomp}):
\begin{enumerate}
\item \emph{Two-phase onboarding (solo coarse search $\to$ anchored refinement):} Zero-run policies and tasks start with full prior uncertainty ($s_{\theta}, s_{\text{task}}$) and rise naturally to the top of Eq.~\eqref{eq:active}. On already calibrated tasks, a brand-new policy first runs solo for 3--5 setups while its skill uncertainty is much larger than setup noise ($s_{\theta} \gg s_{\text{batch}}$), then automatically switches to anchored batches once session noise becomes the bottleneck. Covering broad tasks before narrowing toward ${\sim}50\%$-pass tasks also avoids overfitting to borderline tasks under specialization (Sec.~\ref{sec:sim_active}).
\item \emph{Square-root anchor rule:} When onboarding one new policy (episode time $\tau_0$) alongside $k$ fast calibrated anchors (time $\tau_a$ each) at comparable pass rates, within-batch skill precision scales as $\frac{k}{k+1}$ while batch time is $\tau_{\text{setup}} + \tau_0 + k\tau_a$, peaking at (Appendix~\ref{app:kstar}):
\begin{equation}
k^* = \sqrt{\frac{\tau_{\text{setup}} + \tau_0}{\tau_a}}.
\label{eq:kstar}
\end{equation}
At equal episode times ($\tau_0 = \tau_a = \tau_{\text{ep}}$), free resets ($\tau_{\text{setup}} = 0$) favor $k = 1$ anchor, while typical tabletop setups ($\tau_{\text{setup}} \approx \tau_{\text{ep}} \approx 45\text{--}60$\,s) give $k^* = \sqrt{2} \approx 1.4$ (1--2 fast anchors). For a slow thinking LLM ($\tau_0 \approx 180$\,s vs.\ $\tau_a \approx 45$\,s), $k^* \approx 2.24$: co-run \emph{two fast reactive anchors}, never wasting minutes on another slow LLM.
\item \emph{Cheap calibration of new tasks and under-sampled leaders:} Because a single scene still carries its own random setup offset, adding extra policies to one setup has diminishing returns for pinning down task difficulty. Equation~\eqref{eq:active} therefore calibrates unseen tasks using two to three fast reactive policies---or pairs two fast reactive anchors alongside an under-sampled top contender---without spending minutes on slow thinking LLMs purely to calibrate a scene (Sec.~\ref{sec:res_audit} and Appendix~\ref{app:droid_sched}).
\end{enumerate}

% =====================================================================================================================
\section{Verification in a ground-truth simulation lab}
\label{sec:sim}

On real robots, we never know a policy's exact true completion rate across hundreds of tasks because running thousands of trials per checkpoint would take months.
Before deploying on hardware, we therefore build a dense simulation bank where true 120-task completion rates \emph{are} known, and subsample small, realistic real-robot budgets from that bank.
We test three progressive questions:
(1)~is our estimator $R_p$ accurate and well-calibrated on small partial-grid samples when policies specialize across tasks or sessions drift (Sec.~\ref{sec:sim_spec}),
(2)~how does it compare against existing benchmark protocols at the same rollout budget and when new models and tasks are added (Sec.~\ref{sec:sim_passive}), and
(3)~does active next-batch scheduling (Eqs.~\ref{eq:active}--\ref{eq:kstar}) cut wall-clock lab time over random batching when setups and slow policies cost real minutes (Sec.~\ref{sec:sim_active})?

\subsection{Ground-truth dataset and simulation protocol}
\label{sec:sim_bank}

We collected $9{,}960$ real-time simulation rollouts across all 120 Franka tasks in RoboLab~\cite{robolab} for the nine policies available during our simulation sweep (the three newer LLMs in Sec.~\ref{sec:protocol} released afterward).
Each of the eight locally hosted reactive policies ran $10$ episodes on every task ($1{,}200$ runs per policy), and zero-shot GPT-6 Astra ran $3$ episodes per task ($360$ runs).
Each policy's 120-task average defines its known \emph{reference completion rate} (with standard error, SE, in percentage points): Praxis-1 40.7\% (SE 0.8), FLUX 3 Action 39.7\% (0.8), FLUX-mimic-x 37.7\% (0.9), Cosmos3 Nano 25.8\% (0.8), $\pi_{0.5}$ 24.8\% (0.9), GR00T N1.7 23.0\% (0.7), Galaxea G0.5 15.4\% (0.7), MolmoAct2 13.0\% (0.6), and GPT-6 Astra 0.6\% (0.3; limited by API latency while RoboLab's 30\,s physics clock keeps running, Sec.~\ref{sec:res_sim2real}).
To simulate a small real-robot campaign at any budget or repeat count, each trial of policy $p$ on task $t$ draws a Bernoulli pass/fail from that cell's empirical pass rate $p_{pt}$.
When injecting synthetic session offsets $\delta_m$, we shift cell log-odds by $-\delta_m$ after clipping $0\%$ and $100\%$ cells to $[0.4\%, 99.6\%]$.
Across repeated campaigns, we score each method by \emph{root-mean-square error} (\textbf{RMSE}, in percentage points vs.\ the 120-task reference rates), \emph{95\% CI coverage} (share of campaigns whose 95\% CI contains the reference rate), and \emph{Kendall rank correlation $\tau$} ($1.0$ = identical ranking).

\subsection{Stress-testing our estimator against practical failure modes}
\label{sec:sim_spec}

Before comparing full benchmark protocols, we test three ways our estimator $R_p$ could fail on small partial-grid budgets:
\begin{itemize}
\item \emph{Does task specialization break $R_p$ or its error bars?} Policies on RoboLab do not follow one universal skill ranking---individual checkpoints pass $80$--$100\%$ on specific packing or stacking tasks that stronger overall policies fail. To test Proposition~\ref{prop:opt}(ii) at finite budgets, we sample 75 random distinct tasks (1 trial each, no setup noise) independently for every policy across $1{,}000$ campaigns and compare $R_p$ against \emph{unadjusted sample averages} and \emph{task-bootstrap confidence intervals}~\cite{efron1979}. Sharing task difficulty across policies lowers rate RMSE from $3.71$ (plain averages) to $3.35$ points with $98.2\%$ 95\% CI coverage ($\ge 96.8\%$ on every policy). Even at 40 runs on the $0.6\%$-pass policy---where nearly $80\%$ of campaigns observe zero passes, collapsing bootstrap intervals to $[0\%, 0\%]$ ($21.5\%$ coverage)---our closed-form 95\% CIs hold $100\%$ coverage.
\item \emph{Do other prior shapes or loss functions work better?} On 75- and 240-run draws, we first compare our Gaussian ($L_2$) prior against \emph{logistic, heavy-tailed Student-$t_3$, and Laplace ($L_1$)} priors. Changing the prior shape moves 75-run RMSE by at most $0.09$ points ($1.64$--$1.67$ points across all four priors at 240 runs; Table~\ref{tab:app_sens}, Appendix~\ref{app:sim_tables}). On difficulty-stratified 75-run draws, we then compare standard logistic cross-entropy against \emph{probit, complementary log-log, and two-parameter logistic (2PL, adding a per-task steepness multiplier)}. Replacing standard logistic ($3.33$ points) with probit ($3.44$), 2PL ($3.53$), or log-log ($3.83$) worsens error in every case, matching Proposition~\ref{prop:opt}(ii).
\item \emph{Do multi-policy batches protect against bad sessions and rig wear?} We inject random session difficulty swings ($\delta_m \sim \mathcal{N}(0, 1.0^2)$, roughly $\pm 23$ percentage points near a 50\% pass rate) across overlapping three-policy batches at 75 runs per policy. \emph{Our task-plus-batch model (Eq.~\ref{eq:rasch})} achieves $4.27$-point RMSE at $95.4\%$ coverage, beating both \emph{plain averages ($5.05$)} and \emph{a batch-only fit that ignores task difficulty ($s_{\text{task}} = 0$, $5.69$)}. Under a temporary 20-point mid-campaign rig drop across setups, co-running randomized batches also cuts pairwise rate-gap RMSE nearly in half compared with testing one policy at a time in sequential blocks ($1.7$ vs.\ $3.1$ points).
\end{itemize}

\begin{table*}[t]
\centering
\caption{Comparison of eight non-adaptive benchmark protocols on the $9{,}960$-run, nine-policy RoboLab dataset at equal runs per policy.}
\label{tab:designs}
\footnotesize
\setlength{\tabcolsep}{2.9pt}
\begin{tabular}{@{}llcccccccccccc@{}}
\toprule
 & & \multicolumn{2}{c}{RMSE (pts)} & \multicolumn{2}{c}{Cover\%} & \multicolumn{2}{c}{Width (pts)} & \multicolumn{2}{c}{Kendall $\tau$} & Flip\% & Runs to match & \multicolumn{2}{c}{Wave-2 growth} \\
\cmidrule(lr){3-4}\cmidrule(lr){5-6}\cmidrule(lr){7-8}\cmidrule(lr){9-10}\cmidrule(l){13-14}
Benchmark design & Representative work & 75 & 240 & 75 & 240 & 75 & 240 & 75 & 240 & (75) & our $\tau$ (75 / 240) & Backfill & Churn\% \\
\midrule
\inputrows tables/designs_arxiv.tex
\bottomrule
\end{tabular}
\par\vspace{2pt}
{\scriptsize\raggedright Tested across 1{,}000 simulated campaigns ($s_{\text{batch}}=0$) at equal budgets of 75 and 240 runs per policy. \textbf{RMSE}: completion-rate error in percentage points vs.\ each policy's 120-task reference rate (dashes mark ranking-only methods---BT and single-use paired Rasch without shared task parameters $b_t$---that output no catalog completion rate). \textbf{Cover\% / Width}: 95\% CI coverage and mean width (points). \textbf{Kendall $\tau$}: rank correlation vs.\ reference order ($1 = $ identical). \textbf{Flip\%}: share of 75-run campaigns reversing two reference-separated policies ($>2\,\text{SE}$). \textbf{Runs to match}: runs per policy needed to match our $\tau$ at 75 or 240 runs. \textbf{Wave-2 growth}: simulates benchmark expansion inside RoboLab by evaluating 4 initial policies on 62 tasks in Wave~1 ($60$ runs/policy), then retiring 5 tasks and revealing the remaining 58 RoboLab tasks and 5 policies in Wave~2 ($60$ runs/policy). \textbf{Backfill} is extra runs required per initial policy to cover Wave~2, and \textbf{Churn\%} is how often adding Wave~2 flips rankings among the initial 4 policies.\par}
\end{table*}

\begin{figure}[t]
\centering
% Vector TikZ plot: Kendall tau vs robot runs per policy on the 9,960-run 9-policy RoboLab grid.
% Log-scaled x-axis: x(B) = 1.95 * ln(B / 40) for B in [40, 720] -> width ~5.63 cm
% y-axis: tau in [0.50, 1.00] -> y(tau) = (tau - 0.50) * 6.5 -> height 3.25 cm
\begin{tikzpicture}[font=\scriptsize, >=Stealth]
  % Grid lines
  \foreach \t/\ylab in {0.50/0.5, 0.60/0.6, 0.70/0.7, 0.80/0.8, 0.90/0.9, 1.00/1.0} {
    \pgfmathsetmacro{\yy}{(\t - 0.50)*6.5}
    \draw[gray!22, very thin] (0,\yy) -- (5.80,\yy);
    \node[left, inner sep=2pt, text=black!80] at (0,\yy) {\ylab};
  }
  \foreach \b in {40, 75, 120, 240, 480, 720} {
    \pgfmathsetmacro{\xx}{1.95*ln(\b/40)}
    \draw[gray!22, very thin] (\xx,0) -- (\xx,3.25);
    \draw[black!70] (\xx,0) -- (\xx,-0.06);
    \node[below, inner sep=2pt, text=black!85] at (\xx,-0.06) {\b};
  }

  % Axes
  \draw[black!85, semithick] (0,3.30) -- (0,0) -- (5.88,0);
  \node[below, font=\scriptsize] at (2.92,-0.38) {Robot runs per policy (log scale)};
  \node[rotate=90, above, font=\scriptsize] at (-0.56,1.62) {Rank correlation (Kendall $\tau$)};

  % Colors (Okabe-Ito colorblind-safe)
  \definecolor{cOurs}{HTML}{0072B2}
  \definecolor{cArena}{HTML}{D55E00}
  \definecolor{cPaired}{HTML}{CC79A7}
  \definecolor{cS10}{HTML}{009E73}
  \definecolor{cS25}{HTML}{E69F00}

  % Fixed suite, 25 runs/task
  \draw[cS25, thick, densely dashed]
    ({1.95*ln(40/40)},{(0.534-0.5)*6.5}) --
    ({1.95*ln(60/40)},{(0.601-0.5)*6.5}) --
    ({1.95*ln(75/40)},{(0.597-0.5)*6.5}) --
    ({1.95*ln(90/40)},{(0.650-0.5)*6.5}) --
    ({1.95*ln(120/40)},{(0.676-0.5)*6.5}) --
    ({1.95*ln(180/40)},{(0.748-0.5)*6.5}) --
    ({1.95*ln(240/40)},{(0.769-0.5)*6.5}) --
    ({1.95*ln(360/40)},{(0.820-0.5)*6.5}) --
    ({1.95*ln(480/40)},{(0.838-0.5)*6.5}) --
    ({1.95*ln(720/40)},{(0.864-0.5)*6.5});

  % Fixed suite, 10 runs/task
  \draw[cS10, thick, dashdotted]
    ({1.95*ln(40/40)},{(0.639-0.5)*6.5}) --
    ({1.95*ln(60/40)},{(0.701-0.5)*6.5}) --
    ({1.95*ln(75/40)},{(0.730-0.5)*6.5}) --
    ({1.95*ln(90/40)},{(0.745-0.5)*6.5}) --
    ({1.95*ln(120/40)},{(0.790-0.5)*6.5}) --
    ({1.95*ln(180/40)},{(0.825-0.5)*6.5}) --
    ({1.95*ln(240/40)},{(0.850-0.5)*6.5}) --
    ({1.95*ln(360/40)},{(0.869-0.5)*6.5}) --
    ({1.95*ln(480/40)},{(0.886-0.5)*6.5}) --
    ({1.95*ln(720/40)},{(0.912-0.5)*6.5});

  % Paired Rasch
  \draw[cPaired, thick, densely dotted]
    ({1.95*ln(40/40)},{(0.773-0.5)*6.5}) --
    ({1.95*ln(75/40)},{(0.825-0.5)*6.5}) --
    ({1.95*ln(120/40)},{(0.855-0.5)*6.5}) --
    ({1.95*ln(180/40)},{(0.870-0.5)*6.5}) --
    ({1.95*ln(240/40)},{(0.883-0.5)*6.5}) --
    ({1.95*ln(360/40)},{(0.899-0.5)*6.5}) --
    ({1.95*ln(480/40)},{(0.910-0.5)*6.5}) --
    ({1.95*ln(720/40)},{(0.928-0.5)*6.5});

  % Arena BT
  \draw[cArena, thick]
    ({1.95*ln(40/40)},{(0.738-0.5)*6.5}) --
    ({1.95*ln(60/40)},{(0.788-0.5)*6.5}) --
    ({1.95*ln(75/40)},{(0.812-0.5)*6.5}) --
    ({1.95*ln(90/40)},{(0.824-0.5)*6.5}) --
    ({1.95*ln(120/40)},{(0.846-0.5)*6.5}) --
    ({1.95*ln(150/40)},{(0.854-0.5)*6.5}) --
    ({1.95*ln(180/40)},{(0.863-0.5)*6.5}) --
    ({1.95*ln(240/40)},{(0.879-0.5)*6.5}) --
    ({1.95*ln(360/40)},{(0.894-0.5)*6.5}) --
    ({1.95*ln(480/40)},{(0.903-0.5)*6.5}) --
    ({1.95*ln(720/40)},{(0.920-0.5)*6.5});

  % Ours
  \draw[cOurs, very thick]
    ({1.95*ln(40/40)},{(0.802-0.5)*6.5}) --
    ({1.95*ln(75/40)},{(0.855-0.5)*6.5}) --
    ({1.95*ln(120/40)},{(0.894-0.5)*6.5}) --
    ({1.95*ln(240/40)},{(0.920-0.5)*6.5}) --
    ({1.95*ln(360/40)},{(0.936-0.5)*6.5});
  \foreach \b/\tv in {75/0.855, 120/0.894, 240/0.920, 360/0.936} {
    \fill[cOurs] ({1.95*ln(\b/40)},{(\tv-0.5)*6.5}) circle (1.4pt);
  }

  % Horizontal sample-efficiency span at tau = 0.855 (75 runs -> 153 runs for BT arena)
  \pgfmathsetmacro{\yref}{(0.855 - 0.50)*6.5}
  \pgfmathsetmacro{\xseventyfive}{1.95*ln(75/40)}
  \pgfmathsetmacro{\xarena}{1.95*ln(153/40)}
  \draw[<->, black!75, semithick] (\xseventyfive+0.05,\yref) -- (\xarena-0.03,\yref);
  \draw[black!55, very thin] ({0.5*(\xseventyfive+\xarena)},\yref) -- (1.18,2.92);
  \node[fill=white, fill opacity=0.92, text opacity=1, inner sep=1.5pt, font=\fontsize{6}{7}\selectfont] at (1.05,3.03) {$2.0\times$ runs to match};

  % Compact legend in bottom-right region
  \begin{scope}[shift={(2.62,0.16)}, font=\fontsize{6.1}{7.2}\selectfont]
    \fill[white, fill opacity=0.93, draw=black!20, rounded corners=1pt] (-0.08,-0.10) rectangle (3.14,1.46);
    \draw[cOurs, very thick] (0,1.28) -- (0.40,1.28); \fill[cOurs] (0.20,1.28) circle (1.2pt);
    \node[right, inner sep=2pt] at (0.43,1.28) {\textbf{Calibrated Rasch (ours)}};
    \draw[cArena, thick] (0,0.98) -- (0.40,0.98);
    \node[right, inner sep=2pt] at (0.43,0.98) {Arena (Bradley--Terry)};
    \draw[cPaired, thick, densely dotted] (0,0.68) -- (0.40,0.68);
    \node[right, inner sep=2pt] at (0.43,0.68) {Paired Rasch (1-use task)};
    \draw[cS10, thick, dashdotted] (0,0.38) -- (0.40,0.38);
    \node[right, inner sep=2pt] at (0.43,0.38) {Fixed suite (10 runs/task)};
    \draw[cS25, thick, densely dashed] (0,0.08) -- (0.40,0.08);
    \node[right, inner sep=2pt] at (0.43,0.08) {Fixed suite (25 runs/task)};
  \end{scope}
\end{tikzpicture}
\caption{Non-adaptive ranking accuracy (Kendall $\tau$ vs.\ reference order, $1 = $ identical) across equal random robot runs per policy on the $9{,}960$-run RoboLab dataset (ours plotted to 360 runs). Pairwise BT arenas need $2.0\times$ as many runs ($153$) to match our $\tau$ at $75$ runs ($0.855$), and $3.0\times$ ($723$) to match $240$ runs. Narrow fixed suites ($10$ or $25$ repeats per task) suffer severe task-sampling error, whereas wide 1-run suites and plain averages track closely on static complete draws before breaking on partial grids and Wave-2 growth (Table~\ref{tab:designs}).}
\label{fig:sim_curves}
\end{figure}
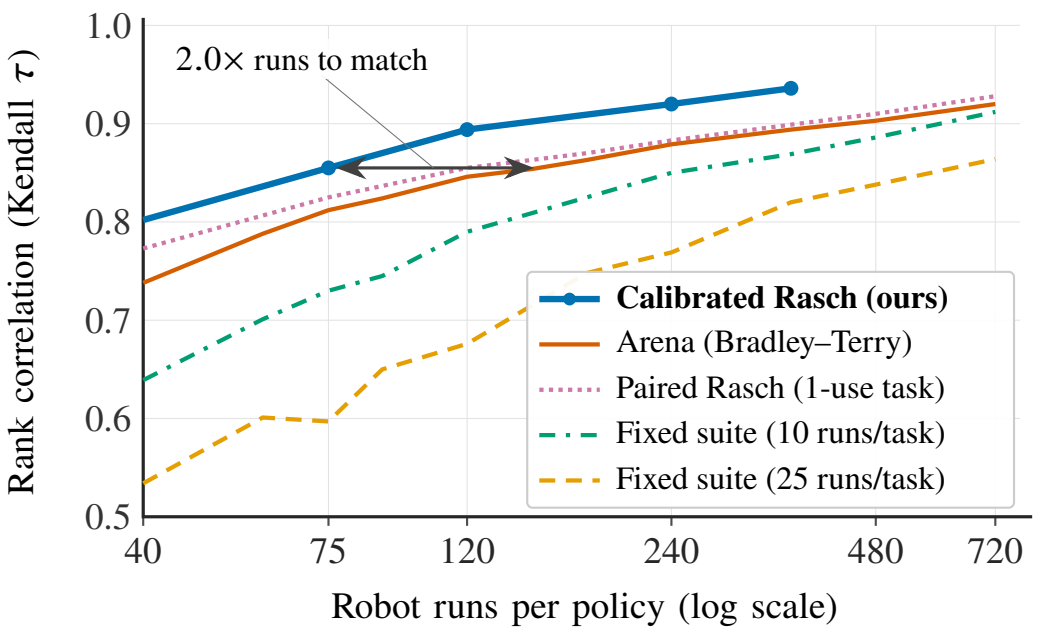

\subsection{Comparing against existing benchmark protocols}
\label{sec:sim_passive}

We next compare eight non-adaptive benchmark protocols head-to-head across $1{,}000$ campaigns ($s_{\text{batch}} = 0$; Table~\ref{tab:designs} and Fig.~\ref{fig:sim_curves}) under two settings.
First, in a \emph{static budget test} at 75 or 240 runs per policy, we evaluate three protocol families.
Lockstep \emph{fixed suites} test all policies on the same random task subset at 10, 25, or 1 repeats per task.
Pairwise \emph{1v1 arenas} draw random policy pairs per task and rank them via Bradley--Terry or single-use paired Rasch (which gives each 1v1 match an unshared difficulty offset rather than sharing $b_t$~\cite{robocolosseum}, outputting rankings without completion rates).
We also evaluate \emph{unpaired post-hoc matched BT} (matching independent solo runs that happened to hit the same task, then dropping ties~\cite{scaleevals2026}), \emph{plain sample averages}, and \emph{our calibrated Rasch fit} on the same independent random draws.

Second, to mimic real-world benchmark growth inside simulation (\emph{Wave-2 expansion}), we split RoboLab's 9 policies and 120 tasks into two waves.
In Wave~1, 4 initial policies run 60 trials each across 62 tasks.
In Wave~2, 5 Wave-1 tasks are retired while the remaining 58 RoboLab tasks and 5 policies enter at 60 trials per new policy.
We measure how many backfill runs each protocol demands on the initial 4 policies and how often initial rankings flip:
\begin{itemize}
\item \emph{Narrow fixed suites miss task breadth (\des{2}, \des{3}).} Spending 75 runs on 10 or 25 repeats of just 7 or 3 tasks measures those few tasks well while missing the rest of the 120-task catalog. Their 95\% intervals cover true 120-task rates in only 39--62\% of draws and flip separated policy pairs in 44\% and 78\% of campaigns.
\item \emph{Dropping ties doubles or triples arena rollout cost (\des{1}, \des{3}).} Because ${\sim}75\%$ of binary pairs tie, BT arenas need $153$ runs per policy ($2.0\times$) to match our 75-run ranking accuracy ($\tau = 0.855$), and $723$ runs ($3.0\times$) to match 240 runs ($120$ and $607$ runs for single-use paired Rasch). Unpaired post-hoc matched BT recovers static ranking accuracy without backfills, yet outputs no completion rate (\des{1}) and nearly doubles Wave-2 rank churn ($4.0\%$ vs.\ $2.4\%$).
\item \emph{Partial-grid linking avoids backfills when the benchmark grows (\des{2}).} A wide 1-run suite works when all policies run the same fixed task list once, yet breaks on Wave-2 expansion. Maintaining a full suite requires 60 backfilled runs per initial policy (56 for the 60-task wide suite, which already covered 4 remaining tasks), while freezing scores without backfills flips initial rankings in 23.7\% of waves (32.2\% in arenas). Linking waves through shared tasks requires \emph{zero} backfills, holds rank churn to 2.4\% (vs.\ 8.4\% for plain averages), and predicts initial policies' expanded-suite rates at $3.83$-point RMSE ($97.0\%$ cover). Moreover, in an adversarial split where Wave~2 holds the 60 hardest RoboLab tasks ($42.5\% \to 23.5\%$ catalog mean), task calibration cuts non-backfilled error $3\times$ ($6.9$ vs.\ $20.8$ points for plain averages).
\end{itemize}

\begin{figure*}[t]
\centering
% Three-panel vector TikZ figure (two-column width) for standalone arXiv paper (9,960-run 9-policy RoboLab bank, 80 campaigns/panel):
% (a) Cold-start mixed-speed board (0 prior runs; 5 fast 45s policies + 4 slow 192s LLMs, H in [80, 240] min)
% (b) Mid-campaign mixed growth (5 uneven policies on 30 tasks + 4 zero-run entrants + 90 zero-run tasks, H in [80, 240] min)
% (c) Onboarding a 4-model release wave onto a live calibrated board (2 fast 45s + 2 slow 180s entrants, H in [60, 240] min)
\begin{tikzpicture}[font=\scriptsize, >=Stealth]
  \definecolor{cOurs}{HTML}{0072B2}
  \definecolor{cB4}{HTML}{009E73}
  \definecolor{cPair}{HTML}{D55E00}
  \definecolor{cSolo}{HTML}{E69F00}

  % Shared top legend bar across all three panels
  \begin{scope}[shift={(1.35,3.66)}, font=\fontsize{6.4}{7.5}\selectfont]
    \draw[cSolo, thick, densely dashed] (0,0) -- (0.45,0);
    \node[right, inner sep=2pt] at (0.48,0) {Random solo ($|B|{=}1$)};

    \draw[cPair, thick, dashdotted] (3.55,0) -- (4.00,0);
    \node[right, inner sep=2pt] at (4.03,0) {Random pairs ($|B|{=}2$)};

    \draw[cB4, thick, densely dotted] (7.20,0) -- (7.65,0);
    \node[right, inner sep=2pt] at (7.68,0) {Random batches ($|B|{=}4$)};

    \draw[cOurs, very thick] (11.05,0) -- (11.50,0);
    \fill[cOurs] (11.275,0) circle (1.3pt);
    \node[right, inner sep=2pt, text=cOurs] at (11.53,0) {\textbf{Active Policy-MSE (Eq.~\ref{eq:active})}};
  \end{scope}

  % ==================== PANEL (a): Cold-start mixed-speed board (y in [8, 16], x in [80, 240]) ====================
  \begin{scope}[shift={(0,0)}]
    \foreach \ry in {8, 10, 12, 14, 16} {
      \pgfmathsetmacro{\yy}{(\ry-8.0)/8.0*3.00}
      \draw[gray!22, very thin] (0,\yy) -- (4.70,\yy);
      \node[left, inner sep=2pt, text=black!80] at (0,\yy) {\ry};
    }
    \foreach \bx in {80, 140, 200, 240} {
      \pgfmathsetmacro{\xx}{(\bx-80)/160*4.70}
      \draw[gray!22, very thin] (\xx,0) -- (\xx,3.00);
      \draw[black!70] (\xx,0) -- (\xx,-0.06);
      \node[below, inner sep=2pt, text=black!85] at (\xx,-0.06) {\bx};
    }
    \draw[black!85, semithick] (0,3.08) -- (0,0) -- (4.80,0);
    \node[above, font=\fontsize{6.6}{7.6}\selectfont] at (2.35,3.06) {\textbf{Cold-start board} ($0$ runs; $45$\,s + $192$\,s)};
    \node[below, font=\scriptsize] at (2.35,-0.38) {(a) Lab budget $H$ (min)};
    \node[rotate=90, above, font=\scriptsize] at (-0.48,1.50) {9-policy rate RMSE (pts)};

    % Random solo: (80,13.86), (140,12.80), (200,11.62), (240,11.05)
    \draw[cSolo, thick, densely dashed]
      ({(80-80)/160*4.70},{(13.86-8)/8*3.00}) --
      ({(140-80)/160*4.70},{(12.80-8)/8*3.00}) --
      ({(200-80)/160*4.70},{(11.62-8)/8*3.00}) --
      ({(240-80)/160*4.70},{(11.05-8)/8*3.00});

    % Random pairs: (80,13.63), (140,11.87), (200,10.63), (240,9.82)
    \draw[cPair, thick, dashdotted]
      ({(80-80)/160*4.70},{(13.63-8)/8*3.00}) --
      ({(140-80)/160*4.70},{(11.87-8)/8*3.00}) --
      ({(200-80)/160*4.70},{(10.63-8)/8*3.00}) --
      ({(240-80)/160*4.70},{(9.82-8)/8*3.00});

    % Random batches (|B|=4): (80,14.72), (140,12.12), (200,10.85), (240,9.96)
    \draw[cB4, thick, densely dotted]
      ({(80-80)/160*4.70},{(14.72-8)/8*3.00}) --
      ({(140-80)/160*4.70},{(12.12-8)/8*3.00}) --
      ({(200-80)/160*4.70},{(10.85-8)/8*3.00}) --
      ({(240-80)/160*4.70},{(9.96-8)/8*3.00});

    % Active Policy-MSE (Eq. 2): (80,13.79), (140,11.32), (200,9.80), (240,8.59)
    \draw[cOurs, very thick]
      ({(80-80)/160*4.70},{(13.79-8)/8*3.00}) --
      ({(140-80)/160*4.70},{(11.32-8)/8*3.00}) --
      ({(200-80)/160*4.70},{(9.80-8)/8*3.00}) --
      ({(240-80)/160*4.70},{(8.59-8)/8*3.00});
    \foreach \bx/\rv in {80/13.79, 140/11.32, 200/9.80, 240/8.59} {
      \fill[cOurs] ({(\bx-80)/160*4.70},{(\rv-8)/8*3.00}) circle (1.4pt);
    }
  \end{scope}

  % ==================== PANEL (b): Mixed growth (y in [6.5, 11.0], x in [80, 240]) ====================
  \begin{scope}[shift={(6.00,0)}]
    \foreach \ry in {7, 8, 9, 10, 11} {
      \pgfmathsetmacro{\yy}{(\ry-6.5)/4.5*3.00}
      \draw[gray!22, very thin] (0,\yy) -- (4.70,\yy);
      \node[left, inner sep=2pt, text=black!80] at (0,\yy) {\ry};
    }
    \foreach \bx in {80, 140, 200, 240} {
      \pgfmathsetmacro{\xx}{(\bx-80)/160*4.70}
      \draw[gray!22, very thin] (\xx,0) -- (\xx,3.00);
      \draw[black!70] (\xx,0) -- (\xx,-0.06);
      \node[below, inner sep=2pt, text=black!85] at (\xx,-0.06) {\bx};
    }
    \draw[black!85, semithick] (0,3.08) -- (0,0) -- (4.80,0);
    \node[above, font=\fontsize{6.6}{7.6}\selectfont] at (2.35,3.06) {\textbf{Mixed growth} ($+4$ policies, $+90$ tasks)};
    \node[below, font=\scriptsize] at (2.35,-0.38) {(b) Lab budget $H$ (min)};
    \node[rotate=90, above, font=\scriptsize] at (-0.44,1.50) {9-policy rate RMSE (pts)};

    % Random solo: (80,10.45), (140,9.92), (200,9.36), (240,8.93)
    \draw[cSolo, thick, densely dashed]
      ({(80-80)/160*4.70},{(10.45-6.5)/4.5*3.00}) --
      ({(140-80)/160*4.70},{(9.92-6.5)/4.5*3.00}) --
      ({(200-80)/160*4.70},{(9.36-6.5)/4.5*3.00}) --
      ({(240-80)/160*4.70},{(8.93-6.5)/4.5*3.00});

    % Random pairs: (80,9.98), (140,9.05), (200,8.43), (240,8.14)
    \draw[cPair, thick, dashdotted]
      ({(80-80)/160*4.70},{(9.98-6.5)/4.5*3.00}) --
      ({(140-80)/160*4.70},{(9.05-6.5)/4.5*3.00}) --
      ({(200-80)/160*4.70},{(8.43-6.5)/4.5*3.00}) --
      ({(240-80)/160*4.70},{(8.14-6.5)/4.5*3.00});

    % Random batches (|B|=4): (80,9.65), (140,9.00), (200,8.15), (240,7.71)
    \draw[cB4, thick, densely dotted]
      ({(80-80)/160*4.70},{(9.65-6.5)/4.5*3.00}) --
      ({(140-80)/160*4.70},{(9.00-6.5)/4.5*3.00}) --
      ({(200-80)/160*4.70},{(8.15-6.5)/4.5*3.00}) --
      ({(240-80)/160*4.70},{(7.71-6.5)/4.5*3.00});

    % Active Policy-MSE (Eq. 2): (80,9.72), (140,8.49), (200,7.70), (240,7.11)
    \draw[cOurs, very thick]
      ({(80-80)/160*4.70},{(9.72-6.5)/4.5*3.00}) --
      ({(140-80)/160*4.70},{(8.49-6.5)/4.5*3.00}) --
      ({(200-80)/160*4.70},{(7.70-6.5)/4.5*3.00}) --
      ({(240-80)/160*4.70},{(7.11-6.5)/4.5*3.00});
    \foreach \bx/\rv in {80/9.72, 140/8.49, 200/7.70, 240/7.11} {
      \fill[cOurs] ({(\bx-80)/160*4.70},{(\rv-6.5)/4.5*3.00}) circle (1.4pt);
    }
  \end{scope}

  % ==================== PANEL (c): Onboarding 4-model wave onto live board (y in [5.5, 12.5], x in [60, 240]) ====================
  \begin{scope}[shift={(12.00,0)}]
    \foreach \ry in {6, 8, 10, 12} {
      \pgfmathsetmacro{\yy}{(\ry-5.5)/7.0*3.00}
      \draw[gray!22, very thin] (0,\yy) -- (4.70,\yy);
      \node[left, inner sep=2pt, text=black!80] at (0,\yy) {\ry};
    }
    \foreach \bx in {60, 120, 180, 240} {
      \pgfmathsetmacro{\xx}{(\bx-60)/180*4.70}
      \draw[gray!22, very thin] (\xx,0) -- (\xx,3.00);
      \draw[black!70] (\xx,0) -- (\xx,-0.06);
      \node[below, inner sep=2pt, text=black!85] at (\xx,-0.06) {\bx};
    }
    \draw[black!85, semithick] (0,3.08) -- (0,0) -- (4.80,0);
    \node[above, font=\fontsize{6.6}{7.6}\selectfont] at (2.35,3.06) {\textbf{New-wave onboarding} ($4$ new models)};
    \node[below, font=\scriptsize] at (2.35,-0.38) {(c) Lab budget $H$ (min)};
    \node[rotate=90, above, font=\scriptsize] at (-0.48,1.50) {4-new-entrant RMSE (pts)};

    % Random solo: (60,10.76), (120,9.35), (180,7.99), (240,7.60)
    \draw[cSolo, thick, densely dashed]
      ({(60-60)/180*4.70},{(10.76-5.5)/7.0*3.00}) --
      ({(120-60)/180*4.70},{(9.35-5.5)/7.0*3.00}) --
      ({(180-60)/180*4.70},{(7.99-5.5)/7.0*3.00}) --
      ({(240-60)/180*4.70},{(7.60-5.5)/7.0*3.00});

    % Random pairs: (60,11.40), (120,10.11), (180,8.24), (240,7.69)
    \draw[cPair, thick, dashdotted]
      ({(60-60)/180*4.70},{(11.40-5.5)/7.0*3.00}) --
      ({(120-60)/180*4.70},{(10.11-5.5)/7.0*3.00}) --
      ({(180-60)/180*4.70},{(8.24-5.5)/7.0*3.00}) --
      ({(240-60)/180*4.70},{(7.69-5.5)/7.0*3.00});

    % Random batches (|B|=4): (60,11.87), (120,9.88), (180,8.70), (240,7.71)
    \draw[cB4, thick, densely dotted]
      ({(60-60)/180*4.70},{(11.87-5.5)/7.0*3.00}) --
      ({(120-60)/180*4.70},{(9.88-5.5)/7.0*3.00}) --
      ({(180-60)/180*4.70},{(8.70-5.5)/7.0*3.00}) --
      ({(240-60)/180*4.70},{(7.71-5.5)/7.0*3.00});

    % Active Policy-MSE (Eq. 2): (60,9.74), (120,7.60), (180,6.76), (240,6.16)
    \draw[cOurs, very thick]
      ({(60-60)/180*4.70},{(9.74-5.5)/7.0*3.00}) --
      ({(120-60)/180*4.70},{(7.60-5.5)/7.0*3.00}) --
      ({(180-60)/180*4.70},{(6.76-5.5)/7.0*3.00}) --
      ({(240-60)/180*4.70},{(6.16-5.5)/7.0*3.00});
    \foreach \bx/\rv in {60/9.74, 120/7.60, 180/6.76, 240/6.16} {
      \fill[cOurs] ({(\bx-60)/180*4.70},{(\rv-5.5)/7.0*3.00}) circle (1.4pt);
    }

    % 2x wall-clock speedup callout from (120m, 7.60) to (240m, 7.60)
    \draw[cOurs!80!black, <->, thin] ({(124-60)/180*4.70},{(7.60-5.5)/7.0*3.00}) -- ({(236-60)/180*4.70},{(7.60-5.5)/7.0*3.00});
    \node[below, inner sep=1.5pt, font=\fontsize{5.6}{6.5}\selectfont, text=cOurs!90!black, fill=white, fill opacity=0.85, text opacity=1]
      at ({(180-60)/180*4.70},{(7.52-5.5)/7.0*3.00}) {$2{\times}$ faster vs.\ random};
  \end{scope}
\end{tikzpicture}
\caption{\textbf{Active Policy-MSE scheduling across the full benchmark lifecycle on the $9{,}960$-run RoboLab dataset ($s_{\text{batch}} = 0.75$, $\tau_{\text{setup}} = 90$\,s, 80 campaigns/panel).} \textbf{(a) Cold-start board:} Starting from zero runs across five fast ($45$\,s) and four slow ($192$\,s) policies, Eq.~\eqref{eq:active} balances fast and slow models to beat all random partial-grid schedules ($8.59$ vs.\ $9.82$--$11.05$\,pts at $240$\,min; $95.4\%$ cover). \textbf{(b) Mixed growth:} Expanding 5 uneven policies on 30 tasks with \emph{4 zero-run policies} and \emph{90 zero-run tasks} ($45$\,s vs.\ $180$\,s), Eq.~\eqref{eq:active} cuts 9-policy RMSE to $7.11$\,pts ($6.96$\,pts on the 4 zero-run entrants, $95.6\%$ cover) versus $7.71$--$8.93$\,pts for random batching. \textbf{(c) New-wave onboarding:} When 4 new checkpoints (2 fast, 2 slow) join a calibrated 5-policy board, Eq.~\eqref{eq:active} reaches $7.60$-pt entrant RMSE in $120$\,min---matching random solo, 1v1, and 4-policy schedules at $240$\,min ($2\times$ wall-clock speedup; $6.16$\,pts at $240$\,min, Table~\ref{tab:app_mixed}).}
\label{fig:active_sched}
\end{figure*}
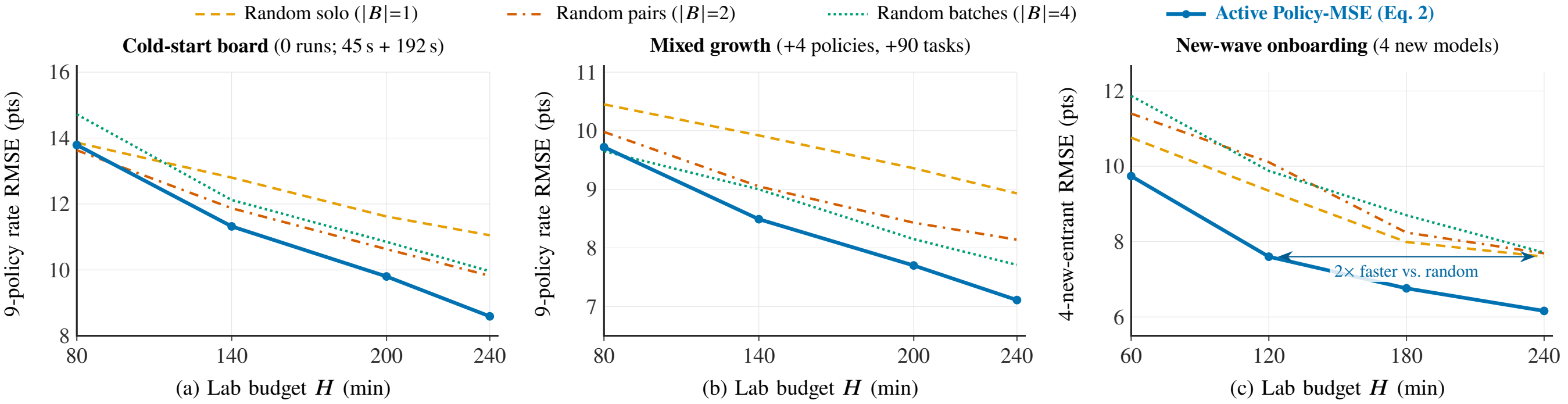

\subsection{Active batch scheduling under wall-clock lab time}
\label{sec:sim_active}

Sections~\ref{sec:sim_spec}--\ref{sec:sim_passive} drew tasks at random with free setups.
On real hardware, preparing a tabletop scene takes time, policies run at very different speeds, and setup difficulty varies from batch to batch ($s_{\text{batch}} = 0.75$ logits, roughly $\pm 18$ percentage points near 50\% pass).
Moreover, because Proposition~\ref{prop:opt}(ii) assumed uniform random task draws, we must check that actively picking informative tasks does not bias completion rates on specialized policies.
We test both full-board scheduling across three operational lifecycle stages and single-checkpoint onboarding (Tables~\ref{tab:app_mixed}--\ref{tab:app_entrant}, Appendix~\ref{app:sim_tables}):

\textbf{Scenario 1: Full-lifecycle scheduling across cold start, mixed growth, and release waves.}
Across 80 simulated campaigns per panel ($\tau_{\text{setup}} = 90$\,s, refitting Empirical Bayes online; Fig.~\ref{fig:active_sched}a--c and Table~\ref{tab:app_mixed}), we compare \emph{one zero-tuning Policy-MSE objective (Eq.~\ref{eq:active})} against \emph{random solo runs ($|B|=1$)}, \emph{random pairs ($|B|=2$)}, and \emph{random 4-policy batches ($|B|=4$)}.
On an empty \emph{cold-start board} with five $45$\,s policies and four $192$\,s LLM-speed policies (Fig.~\ref{fig:active_sched}a), Eq.~\eqref{eq:active} calibrates tasks with fast models while scheduling anchored runs on slow models, cutting $240$\,min RMSE to $8.59$ points at $95.4\%$ coverage versus $9.82$--$11.05$ for random partial-grid schedules (and $9.29$ for 9-policy lockstep, which visits only $11\%$ of tasks).
During \emph{mid-campaign mixed growth}---starting from 5 uneven policies on 30 tasks plus 4 zero-run policies and 90 zero-run tasks (Fig.~\ref{fig:active_sched}b)---Eq.~\eqref{eq:active} reaches $7.11$-point overall RMSE and $6.96$-point new-entrant RMSE ($95.6\%$ coverage), ahead of random solo ($8.93$), pairs ($8.14$), and 4-policy batches ($7.71$).
Most practically, when \emph{onboarding a 4-model release wave} (two $45$\,s and two $180$\,s checkpoints) onto an active 5-policy board (Fig.~\ref{fig:active_sched}c), Eq.~\eqref{eq:active} automatically focuses setups on the four entrants paired with fast calibrated anchors, reaching $7.60$-point entrant RMSE in $120$\,min---matching $240$\,min of random solo ($7.60$), pairs ($7.69$), or 4-policy batches ($7.71$) in \emph{half the robot time} ($6.16$ points at $240$\,min).

\textbf{Scenario 2: A simple rule for onboarding one new policy.}
Suppose an engineering team benchmarks one newly trained checkpoint against an already calibrated board during a new afternoon session carrying a session-wide offset ($\sim \mathcal{N}(0, 0.6^2)$ logits, ${\sim}\pm 14$ points near 50\% pass).
Setup takes $\tau_{\text{setup}} = 2\tau_{\text{ep}}$ and the wall-clock budget is $H = 180\tau_{\text{ep}}$---enough for 60 solo setups, 45 one-anchor setups, or 36 two-anchor setups---tested across each of the eight reactive policies (Table~\ref{tab:app_entrant}).
We compare \emph{solo runs ($k = 0$)}, \emph{a weak $0.6\%$-pass anchor}, and \emph{an oracle single anchor ($k = 1$)} matched to the entrant's unknown skill on random or ${\sim}50\%$-pass tasks.
Against these baselines, we test \emph{Eq.~\eqref{eq:kstar}'s two fixed bracketing anchors} ($k^* = \sqrt{3} \approx 2$: lower-tier 13\% MolmoAct2 plus top-tier 41\% Praxis-1) and \emph{two-stage onboarding} (8 mid-difficulty setups with both bracketing anchors, then one matched anchor on estimated ${\sim}50\%$-pass tasks).
Because solo runs cannot separate the entrant's skill from that afternoon's session offset, they fail 95\% coverage ($86$--$89\%$), while the weak anchor wastes runs on $0$--$0$ ties ($43.1$-point width).
Matching Eq.~\eqref{eq:kstar}, one oracle anchor wins when resets are free ($\tau_{\text{setup}} = 0$, $6.00$ vs.\ $6.07$ points).
Once setup takes $\tau_{\text{setup}} = 2\tau_{\text{ep}}$, however, \emph{two fixed bracketing anchors}---requiring zero prior knowledge of the entrant---beat even the oracle single anchor ($5.77$ vs.\ $5.98$ points; $97.1\%$ cover).
Two-stage task selection cuts error further to $4.65$ points ($96.8\%$ cover, $20.8$-point width vs.\ $5.23$ points for a 1-anchor ${\sim}50\%$-task oracle).

% =====================================================================================================================
\section{Physical DROID benchmark protocol}
\label{sec:protocol}

Deploying our framework on physical robots fixes the two operational scope choices left open by Proposition~\ref{prop:design}---defining the public task pool $C$ from DROID and setting the episode time cap to $T = 240$\,s---to build PhAIL (\href{https://phail.ai}{\texttt{phail.ai}}).

\textbf{Public task pool sampled from DROID ($C$).}
To avoid custom in-house tasks tailored to a favored model family, every instruction is drawn word-for-word from the public DROID dataset~\cite{khazatsky2024droid}, expanding from our earlier single-skill pick-and-place benchmark~\cite{arkhangelskiy2026phail} to broad tabletop manipulation.
Filtering DROID's ${\sim}125{,}000$ human-annotated episodes to objects in our physical kit retains roughly half of the dataset (${\sim}13{,}000$ distinct instructions), from which we programmatically sampled 314 one- to three-step tasks matching DROID's natural verb proportions (pick-and-place, move/slide, open/close, wipe, rotate, stack, fold, and press).
Because this draw used no manual cherry-picking, 25 tasks involving oversized props (mainly large tablecloths exceeding arm reach) proved physically unsuitable during trials and were retired, leaving $|C| = 289$ live tasks (264 single-step and 25 two- and three-step tasks).
Under \des{2}, the $123$ early trials already recorded on those retired tasks remain in the likelihood alongside the $3{,}665$ trials on live tasks ($3{,}788$ total) to inform policy skills and setup variance.
Headline completion rates $R_p$ average strictly over the 266 tested live tasks ($C_{\text{seen}}$), while the 23 zero-run live tasks remain outside the expectation until Eq.~\eqref{eq:active} schedules them.

\begin{table*}[t]
\centering
\caption{Physical DROID leaderboard on PhAIL (\href{https://phail.ai}{phail.ai}) at $T = 240\,\mathrm{s}$ across 266 tested live tasks (289 in catalog).}
\label{tab:leaderboard}
\footnotesize
\setlength{\tabcolsep}{4.8pt}
\begin{tabular}{@{}llrrccccc@{}}
\toprule
Policy & Paradigm & Runs & Raw\% & Calibrated Rate\% {[95\% CI]} & 1-Step\% & 2--3 Step\% (Raw) & Med.\ success time & 95\% Rank \\
\midrule
Human teleop & Baseline & 263 & 95.8 & 95.6 {[93.3, 97.8]} & 96.8 & 76.9 (19/23) & 26.7\,s & -- \\
\midrule
\textbf{GPT-6.2 Astra} & LLM & 100 & \textbf{81.0} & \textbf{81.1 {[74.1, 88.0]}} & \textbf{85.3} & 29.5 (2/8) & 61.5\,s & \textbf{1} \\
FLUX-mimic-x & Video & 200 & 67.5 & 68.3 {[62.5, 74.0]} & 71.0 & 36.6 (7/18) & 13.0\,s & 2--4 \\
Cosmos3 Nano & World & 504 & 62.9 & 64.5 {[60.8, 68.3]} & 68.3 & 22.3 (9/41) & 33.1\,s & 2--5 \\
Praxis-1 & Video & 263 & 63.1 & 63.0 {[57.7, 68.2]} & 66.1 & 27.3 (6/22) & 22.3\,s & 2--6 \\
Claude Fable 5.2 & LLM & 100 & 61.0 & 60.9 {[52.3, 69.4]} & 65.7 & 10.6 (0/8) & 116.0\,s & 2--7 \\
FLUX 3 Action & World & 522 & 59.6 & 60.6 {[56.9, 64.4]} & 63.7 & 26.6 (12/41) & 19.1\,s & 3--6 \\
GPT-6 Astra & LLM & 264 & 51.9 & 52.3 {[47.0, 57.7]} & 53.9 & 32.9 (8/23) & 117.4\,s & 6--9 \\
$\pi_{0.5}$ & VLA & 252 & 51.6 & 51.7 {[46.2, 57.2]} & 54.2 & 24.2 (6/23) & 22.4\,s & 6--10 \\
GR00T N1.7 & VLA & 258 & 50.0 & 50.0 {[44.5, 55.4]} & 53.0 & 17.8 (4/23) & 19.6\,s & 7--10 \\
Gemini 4 Neon & LLM & 100 & 43.0 & 42.9 {[34.2, 51.6]} & 45.3 & 19.4 (1/8) & 161.9\,s & 8--12 \\
MolmoAct2 & VLA & 482 & 41.1 & 41.5 {[37.5, 45.5]} & 44.6 & 8.5 (3/37) & 27.1\,s & 10--12 \\
Galaxea G0.5 & VLA & 480 & 36.0 & 36.6 {[32.6, 40.5]} & 39.4 & 7.9 (3/42) & 35.9\,s & 11--12 \\
\bottomrule
\end{tabular}
\par\vspace{2pt}
{\scriptsize\raggedright $3{,}788$ judged trials across $1{,}029$ scene batches ($s_{\theta}{=}1.28, s_{\text{task}}{=}1.48, s_{\text{batch}}{=}0.75$ logits; ${\sim}\pm 18$\,pts setup swing). \textbf{Runs / Raw\%}: total recorded trials (including $123$ on retired tasks) and unadjusted pass rate; \textbf{Calibrated Rate\%}: Empirical Bayes rate $R_p$ across the 266 tested live tasks. \textbf{1-Step\% / 2--3 Step\%}: slice-specific Rasch rates refit on tested single-step tasks (244 of 264 live; $3{,}471$ runs) vs.\ two- and three-step tasks (22 of 25 live; $317$ runs, with raw pass/trial counts $k/n$ in parentheses; small-sample slices such as $0/8$ shrink toward task priors rather than collapsing to $0\%$). \textbf{Med.\ success time}: median duration among successful runs $\le 240$\,s. \textbf{95\% Rank}: 2.5th--97.5th percentile rank across posterior draws among autonomous policies.\par}
\end{table*}

\textbf{Hardware, double-blind batches, and asynchronous grading ($T = 240$\,s).}
Physical trials ran from September to December 2026 on DROID Franka FR3 workstations (two angled exterior + one wrist RGB cameras, Robotiq gripper, standard tabletop props), spanning 3{,}788 judged episodes (98.9 robot-hours) across 1{,}029 scene setups.
Those setups comprise 986 multi-policy batches---typically two to seven systems co-run on one prepared scene, including 262 of the 263 human teleoperation runs---plus 43 single-policy runs from interrupted or check sessions linked through $b_t$.
During autonomous runs, operators see only the task prompt to prepare the table and reset props between rollouts, while the orchestrator chooses the policy subset and randomizes execution order inside every batch without revealing policy identities.
Because \des{2} allows arbitrary partial-grid waves, these initial setups ran in staggered multi-policy campaigns as checkpoints released (including 100 scenes co-running all four LLMs alongside one fast reactive anchor).
Section~\ref{sec:res_audit} tests Eq.~\eqref{eq:active} via hardware replay on these batches, and closed-loop scheduling now runs in our live orchestrator.

All leaderboard scores use a four-minute wall-clock cap ($T = 240$\,s): fast reactive policies terminate at 240\,s, whereas the four LLM policies were allowed to continue to 480\,s so we could measure late completions beyond four minutes without altering their 240\,s leaderboard score.
During every autonomous run, the in-room operator logs stage progress and pass/fail at the console while blind to policy identity.
Recorded clips also enter an asynchronous remote grading queue where independent annotators re-score anonymized videos against explicit per-task criteria covering edge cases such as partial wipes or loose folds.
Our analysis uses finalized remote human grades where available (57\% of clips at this snapshot: 99.6\% of teleoperation, 40--71\% across earlier autonomous cohorts, and 11--29\% on the newest late-November waves) and the policy-blind in-room console verdict on the remaining 43\%.
Across nearly 5{,}000 double-graded clips in our cumulative logs, in-room and remote human pass/fail verdicts agree 95.4\% of the time, and an independent video auto-grader agrees 92.5\% across all remaining November clips (Sec.~\ref{sec:res_audit}).

\textbf{Thirteen evaluated systems across four paradigms.}
Uneven run counts across the thirteen evaluated systems reflect staggered release waves and $4\times$ longer LLM episodes, handled directly under \des{2}:
\begin{itemize}
\item \emph{Video and world-action models (4):} video-backbone policies FLUX-mimic-x and Runway Praxis-1~\cite{praxis1}, alongside world-model policies NVIDIA Cosmos3 Nano~\cite{cosmos3} and Black Forest Labs FLUX 3 Action~\cite{flux3action}.
\item \emph{Vision-language-action (VLA) models (4):} Physical Intelligence $\pi_{0.5}$~\cite{pi05}, NVIDIA GR00T N1.7~\cite{groot2025n1}, Ai2 MolmoAct2~\cite{molmoact2}, and Galaxea G0.5~\cite{galaxea_g05}.
\item \emph{General-purpose LLMs (4):} OpenAI GPT-6.2 Astra, Anthropic Claude Fable 5.2, OpenAI GPT-6 Astra~\cite{gpt6astra}, and Google Gemini 4 Neon, evaluated zero-shot via their standard APIs without robotics training.
\item \emph{Human teleoperation baseline (1):} trained teleoperators controlling the same Franka FR3 workstation across 263 tasks under the 240\,s clock.
\end{itemize}

\textbf{Zero-shot LLM control setup.}
To test general-purpose language models on physical hardware without robot-specific fine-tuning, all four LLMs share an identical prompt and tool interface at each provider's medium reasoning/thinking budget setting.
At each call, the model receives three RGB camera views (one wrist view plus two angled tabletop views, with a three-frame history), the current 6-DoF wrist pose and gripper state in the robot base frame, and workspace bounds.
It returns a brief observation note plus one to five target 6-DoF wrist poses and open/close gripper commands executed by a standard Cartesian impedance controller before the next capture.

% =====================================================================================================================
\section{Real-robot results and sim-to-real analysis}
\label{sec:results}

\subsection{Cross-paradigm physical leaderboard}
\label{sec:res_board}

Table~\ref{tab:leaderboard} and Fig.~\ref{fig:hero}c report the physical DROID leaderboard at $T = 240$\,s (mean 95\% CI width 10.6 percentage points), statistically separating 58 of all 78 policy pairs and 46 of the 66 autonomous pairs (pairwise 95\% CIs on $R_p - R_q$ excluding zero):
\begin{enumerate}
\item \emph{A zero-shot general-purpose LLM leads all autonomous policies.} OpenAI GPT-6.2 Astra reaches 81.1\% {[74.1, 88.0]} completion within four minutes, outperforming every other autonomous model by 13 to 45 percentage points and closing to within 14.5 points of human teleoperators (95.6\% {[93.3, 97.8]}, median success time 26.7\,s).
\item \emph{Video and world-action models beat dedicated VLAs across the board.} All four video- and world-model policies---FLUX-mimic-x (68.3\%, finishing successful runs in a brisk 13.0\,s median), Cosmos3 Nano (64.5\%), Praxis-1 (63.0\%), and FLUX 3 Action (60.6\%)---rank ahead of every dedicated VLA ($\pi_{0.5}$ at 51.7\%, GR00T N1.7 at 50.0\%, MolmoAct2 at 41.5\%, and Galaxea G0.5 at 36.6\%).
\item \emph{Multi-step horizons break every autonomous paradigm.} Refitting Eq.~\eqref{eq:rasch} separately on single-step versus two- and three-step tasks (Table~\ref{tab:leaderboard}) exposes the steepest remaining gap to human teleoperation. On single-step tasks, teleoperators reach 96.8\% and GPT-6.2 Astra reaches 85.3\%. On the 22 tested two- and three-step tasks, teleoperators retain 76.9\% (19/23 raw), whereas every autonomous model drops to 7.9--36.6\% with overlapping intervals on small sample counts (FLUX-mimic-x 36.6\% {[17.4, 55.8]}, GPT-6 Astra 32.9\%, GPT-6.2 Astra 29.5\% {[4.3, 54.8]}).
\end{enumerate}

\begin{table}[t]
\centering
\caption{Calibrated completion rate (\%) across single-step manipulation skill families on physical DROID ($T = 240\,\mathrm{s}$).}
\label{tab:skills}
\footnotesize
\setlength{\tabcolsep}{1.3pt}
\begin{tabular}{@{}lccccc@{}}
\toprule
Skill family (tested; runs) & Teleop & Astra\,6.2 & Vid/Wld & LLMs\,(3) & VLA\,(4) \\
\midrule
Pick \& place (71; 1{,}008) & 97.5 & \textbf{93.9} & 76.1 & 63.4 & 56.4 \\
Move / push / rotate (37; 515) & 96.7 & \textbf{90.5} & 71.0 & 74.7 & 51.9 \\
Thin-prop grasps (77; 1{,}063) & 96.8 & \textbf{70.4} & \textbf{69.9} & 44.5 & 49.8 \\
Deformable cloth (26; 413) & 88.7 & \textbf{78.8} & 52.4 & 45.1 & 40.5 \\
Articulated joints (31; 445) & 87.3 & \textbf{79.5} & 50.5 & 47.2 & 27.6 \\
\bottomrule
\end{tabular}
\par\vspace{2pt}
{\scriptsize\raggedright Slice-specific Rasch completion rates across tested live tasks in the 5 main single-step families (242 tested of 262 live single-step tasks, 3{,}444 total runs including retired; 2 miscellaneous tested live tasks with 27 runs omitted). \textbf{Teleop}: human teleoperation; \textbf{Vid/Wld}: mean across 4 video/world policies; \textbf{LLMs\,(3)}: mean across the other 3 LLMs (Fable 5.2, GPT-6 Astra, Neon); \textbf{VLA\,(4)}: mean across $\pi_{0.5}$, GR00T N1.7, MolmoAct2, Galaxea G0.5. Bold marks the leading autonomous column(s).\par}
\end{table}

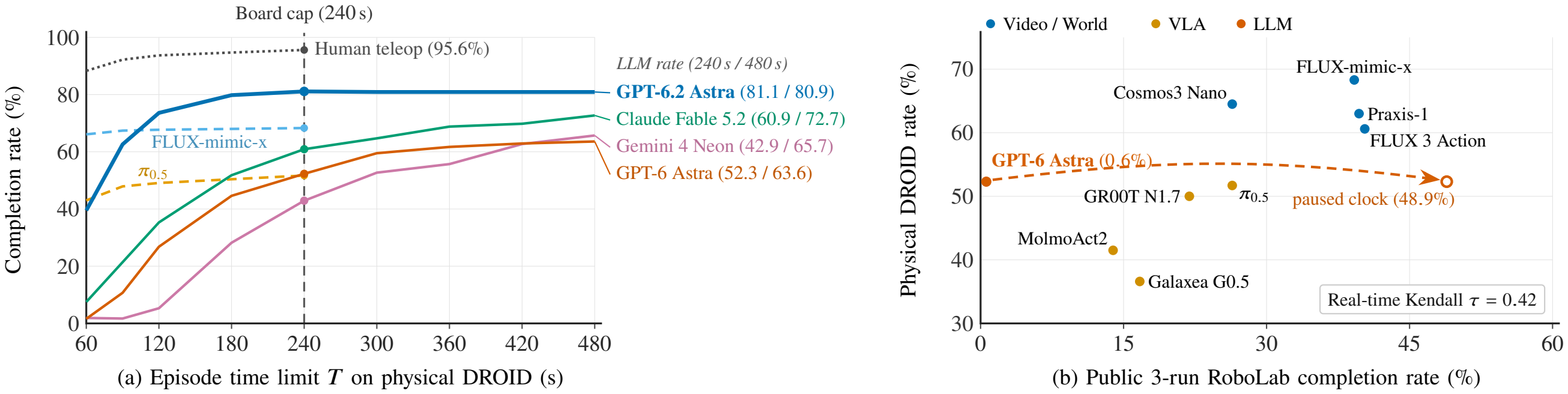
\begin{figure*}[t]
\centering
% Two-panel vector figure (two-column width) for PhAIL_arxiv.pdf:
% (a) Real-robot completion rate vs wall-clock budget T (60s to 480s)
% (b) Physical DROID rate vs public 3-run real-time RoboLab rate across the 9 shared policies (tau = 0.42)
\begin{tikzpicture}[font=\scriptsize, >=Stealth]
  \definecolor{cHum}{HTML}{4D4D4D}
  \definecolor{cA62}{HTML}{0072B2}
  \definecolor{cFab}{HTML}{009E73}
  \definecolor{cA60}{HTML}{D55E00}
  \definecolor{cNeo}{HTML}{CC79A7}
  \definecolor{cMim}{HTML}{56B4E9}
  \definecolor{cVLA}{HTML}{E69F00}

  % ==================== PANEL (a): Time-limit dynamics ====================
  \begin{scope}[shift={(0,0)}]
    \foreach \r in {0, 20, 40, 60, 80, 100} {
      \pgfmathsetmacro{\yy}{\r/100*3.15}
      \draw[gray!22, very thin] (0,\yy) -- (5.60,\yy);
      \node[left, inner sep=2pt, text=black!80] at (0,\yy) {\r};
    }
    \foreach \t in {60, 120, 180, 240, 300, 360, 420, 480} {
      \pgfmathsetmacro{\xx}{(\t-60)/420*5.60}
      \draw[gray!22, very thin] (\xx,0) -- (\xx,3.15);
      \draw[black!70] (\xx,0) -- (\xx,-0.06);
      \node[below, inner sep=2pt, text=black!85] at (\xx,-0.06) {\t};
    }
    % Benchmark cap T=240s vertical line
    \pgfmathsetmacro{\xcap}{(240-60)/420*5.60}
    \draw[black!65, densely dashed, semithick] (\xcap,0) -- (\xcap,3.20);
    \node[above, font=\fontsize{6}{7}\selectfont, text=black!80] at (\xcap,3.18) {Board cap ($240$\,s)};

    % Axes
    \draw[black!85, semithick] (0,3.22) -- (0,0) -- (5.68,0);
    \node[below, font=\scriptsize] at (2.80,-0.38) {(a) Episode time limit $T$ on physical DROID (s)};
    \node[rotate=90, above, font=\scriptsize] at (-0.55,1.58) {Completion rate (\%)};

    % Human (capped at 240s): 88.3, 92.2, 93.7, 94.7, 95.6
    \draw[cHum, thick, densely dotted]
      ({(60-60)/420*5.60},{0.883*3.15}) -- ({(90-60)/420*5.60},{0.922*3.15}) --
      ({(120-60)/420*5.60},{0.937*3.15}) -- ({(180-60)/420*5.60},{0.947*3.15}) --
      ({(240-60)/420*5.60},{0.956*3.15});
    \fill[cHum] (\xcap,{0.956*3.15}) circle (1.2pt);
    \node[right, inner sep=2pt, font=\fontsize{6}{7}\selectfont, text=cHum] at (\xcap+0.04,{0.956*3.15}) {Human teleop (95.6\%)};

    % Reactive policies (capped at 240s): FLUX-mimic-x & pi0.5
    \draw[cMim, thick, densely dashed]
      ({(60-60)/420*5.60},{0.661*3.15}) -- ({(90-60)/420*5.60},{0.674*3.15}) --
      ({(120-60)/420*5.60},{0.677*3.15}) -- ({(180-60)/420*5.60},{0.680*3.15}) --
      ({(240-60)/420*5.60},{0.683*3.15});
    \fill[cMim] (\xcap,{0.683*3.15}) circle (1.2pt);
    \node[below, inner sep=1.2pt, font=\fontsize{5.8}{6.8}\selectfont, text=cMim!80!black] at ({(162-60)/420*5.60},{0.674*3.15}) {FLUX-mimic-x};

    \draw[cVLA, thick, densely dashed]
      ({(60-60)/420*5.60},{0.430*3.15}) -- ({(90-60)/420*5.60},{0.479*3.15}) --
      ({(120-60)/420*5.60},{0.491*3.15}) -- ({(180-60)/420*5.60},{0.504*3.15}) --
      ({(240-60)/420*5.60},{0.517*3.15});
    \fill[cVLA] (\xcap,{0.517*3.15}) circle (1.2pt);
    \node[above, inner sep=1.2pt, font=\fontsize{5.8}{6.8}\selectfont, text=cVLA!85!black] at ({(115-60)/420*5.60},{0.489*3.15}) {$\pi_{0.5}$};

    % Four general-purpose waypoint LLMs (ran to 480s)
    \draw[cA62, very thick]
      ({(60-60)/420*5.60},{0.395*3.15}) -- ({(90-60)/420*5.60},{0.626*3.15}) --
      ({(120-60)/420*5.60},{0.736*3.15}) -- ({(180-60)/420*5.60},{0.798*3.15}) --
      ({(240-60)/420*5.60},{0.811*3.15}) -- ({(300-60)/420*5.60},{0.809*3.15}) --
      ({(360-60)/420*5.60},{0.809*3.15}) -- ({(420-60)/420*5.60},{0.809*3.15}) --
      ({(480-60)/420*5.60},{0.809*3.15});
    \fill[cA62] (\xcap,{0.811*3.15}) circle (1.5pt);

    \draw[cFab, thick]
      ({(60-60)/420*5.60},{0.075*3.15}) -- ({(90-60)/420*5.60},{0.214*3.15}) --
      ({(120-60)/420*5.60},{0.353*3.15}) -- ({(180-60)/420*5.60},{0.518*3.15}) --
      ({(240-60)/420*5.60},{0.609*3.15}) -- ({(300-60)/420*5.60},{0.647*3.15}) --
      ({(360-60)/420*5.60},{0.688*3.15}) -- ({(420-60)/420*5.60},{0.698*3.15}) --
      ({(480-60)/420*5.60},{0.727*3.15});
    \fill[cFab] (\xcap,{0.609*3.15}) circle (1.3pt);

    \draw[cNeo, thick]
      ({(60-60)/420*5.60},{0.019*3.15}) -- ({(90-60)/420*5.60},{0.017*3.15}) --
      ({(120-60)/420*5.60},{0.053*3.15}) -- ({(180-60)/420*5.60},{0.282*3.15}) --
      ({(240-60)/420*5.60},{0.429*3.15}) -- ({(300-60)/420*5.60},{0.527*3.15}) --
      ({(360-60)/420*5.60},{0.557*3.15}) -- ({(420-60)/420*5.60},{0.627*3.15}) --
      ({(480-60)/420*5.60},{0.657*3.15});
    \fill[cNeo] (\xcap,{0.429*3.15}) circle (1.3pt);

    \draw[cA60, thick]
      ({(60-60)/420*5.60},{0.016*3.15}) -- ({(90-60)/420*5.60},{0.107*3.15}) --
      ({(120-60)/420*5.60},{0.268*3.15}) -- ({(180-60)/420*5.60},{0.446*3.15}) --
      ({(240-60)/420*5.60},{0.523*3.15}) -- ({(300-60)/420*5.60},{0.595*3.15}) --
      ({(360-60)/420*5.60},{0.617*3.15}) -- ({(420-60)/420*5.60},{0.629*3.15}) --
      ({(480-60)/420*5.60},{0.636*3.15});
    \fill[cA60] (\xcap,{0.523*3.15}) circle (1.3pt);

    \node[right, inner sep=1pt, font=\fontsize{5.6}{6.6}\selectfont, text=black!65] at (5.80,2.85) {\textit{LLM rate (240\,s / 480\,s)}};
    \draw[cA62, thin] (5.60,{0.809*3.15}) -- (5.77,2.54);
    \node[right, inner sep=1.5pt, font=\fontsize{6}{7}\selectfont, text=cA62] at (5.78,2.54) {\textbf{GPT-6.2 Astra} (81.1 / 80.9)};
    \draw[cFab, thin] (5.60,{0.727*3.15}) -- (5.77,2.24);
    \node[right, inner sep=1.5pt, font=\fontsize{6}{7}\selectfont, text=cFab!90!black] at (5.78,2.24) {Claude Fable 5.2 (60.9 / 72.7)};
    \draw[cNeo, thin] (5.60,{0.657*3.15}) -- (5.77,1.94);
    \node[right, inner sep=1.5pt, font=\fontsize{6}{7}\selectfont, text=cNeo!90!black] at (5.78,1.94) {Gemini 4 Neon (42.9 / 65.7)};
    \draw[cA60, thin] (5.60,{0.636*3.15}) -- (5.77,1.64);
    \node[right, inner sep=1.5pt, font=\fontsize{6}{7}\selectfont, text=cA60!90!black] at (5.78,1.64) {GPT-6 Astra (52.3 / 63.6)};
  \end{scope}

  % ==================== PANEL (b): Sim vs Real across 9 shared policies ====================
  \begin{scope}[shift={(9.85,0)}]
    \foreach \ry in {30, 40, 50, 60, 70} {
      \pgfmathsetmacro{\yy}{(\ry-30)/45*3.15}
      \draw[gray!22, very thin] (0,\yy) -- (6.30,\yy);
      \node[left, inner sep=2pt, text=black!80] at (0,\yy) {\ry};
    }
    \foreach \rx in {0, 15, 30, 45, 60} {
      \pgfmathsetmacro{\xx}{\rx/60*6.30}
      \draw[gray!22, very thin] (\xx,0) -- (\xx,3.15);
      \draw[black!70] (\xx,0) -- (\xx,-0.06);
      \node[below, inner sep=2pt, text=black!85] at (\xx,-0.06) {\rx};
    }
    \draw[black!85, semithick] (0,3.22) -- (0,0) -- (6.38,0);
    \node[below, font=\scriptsize] at (3.15,-0.38) {(b) Public 3-run RoboLab completion rate (\%)};
    \node[rotate=90, above, font=\scriptsize] at (-0.54,1.58) {Physical DROID rate (\%)};

    \pgfmathsetmacro{\xac}{0.6/60*6.30}
    \pgfmathsetmacro{\xap}{48.9/60*6.30}
    \pgfmathsetmacro{\ya}{(52.3-30)/45*3.15}
    \draw[->, cA60, thick, densely dashed] (\xac+0.07,\ya+0.02) to[out=7,in=173] (\xap-0.07,\ya+0.02);
    \fill[cA60] (\xac,\ya) circle (1.6pt);
    \draw[cA60, thick, fill=white] (\xap,\ya) circle (1.6pt);
    \node[above right, inner sep=1.5pt, font=\fontsize{5.9}{7}\selectfont, text=cA60] at (\xac,\ya+0.07) {\textbf{GPT-6 Astra} ($0.6\%$)};
    \node[below left, inner sep=1.5pt, font=\fontsize{5.8}{6.8}\selectfont, text=cA60!90!black] at (\xap+0.15,\ya-0.06) {paused clock ($48.9\%$)};

    \fill[cA62] ({39.2/60*6.30},{(68.3-30)/45*3.15}) circle (1.5pt);
    \node[above, inner sep=2pt, font=\fontsize{5.8}{6.8}\selectfont] at ({39.2/60*6.30},{(68.3-30)/45*3.15}) {FLUX-mimic-x};
    \fill[cA62] ({26.4/60*6.30},{(64.5-30)/45*3.15}) circle (1.5pt);
    \node[above left, inner sep=1.5pt, font=\fontsize{5.8}{6.8}\selectfont] at ({26.4/60*6.30},{(64.5-30)/45*3.15}) {Cosmos3 Nano};
    \fill[cA62] ({39.7/60*6.30},{(63.0-30)/45*3.15}) circle (1.5pt);
    \node[right, inner sep=2.5pt, font=\fontsize{5.8}{6.8}\selectfont] at ({39.7/60*6.30},{(63.0-30)/45*3.15}) {Praxis-1};
    \fill[cA62] ({40.3/60*6.30},{(60.6-30)/45*3.15}) circle (1.5pt);
    \node[below right, inner sep=1.5pt, font=\fontsize{5.8}{6.8}\selectfont] at ({40.3/60*6.30},{(60.6-30)/45*3.15}) {FLUX 3 Action};
    \fill[cVLA!90!black] ({26.4/60*6.30},{(51.7-30)/45*3.15}) circle (1.5pt);
    \node[below right, inner sep=1.5pt, font=\fontsize{5.8}{6.8}\selectfont] at ({26.4/60*6.30},{(51.7-30)/45*3.15}) {$\pi_{0.5}$};
    \fill[cVLA!90!black] ({21.9/60*6.30},{(50.0-30)/45*3.15}) circle (1.5pt);
    \node[left, inner sep=2.5pt, font=\fontsize{5.8}{6.8}\selectfont] at ({21.9/60*6.30},{(50.0-30)/45*3.15}) {GR00T N1.7};
    \fill[cVLA!90!black] ({13.9/60*6.30},{(41.5-30)/45*3.15}) circle (1.5pt);
    \node[above left, inner sep=1.5pt, font=\fontsize{5.8}{6.8}\selectfont] at ({13.9/60*6.30},{(41.5-30)/45*3.15}) {MolmoAct2};
    \fill[cVLA!90!black] ({16.7/60*6.30},{(36.6-30)/45*3.15}) circle (1.5pt);
    \node[right, inner sep=2.5pt, font=\fontsize{5.8}{6.8}\selectfont] at ({16.7/60*6.30},{(36.6-30)/45*3.15}) {Galaxea G0.5};

    \begin{scope}[shift={(0.05,3.30)}, font=\fontsize{5.8}{6.8}\selectfont]
      \fill[cA62] (0.06,0.00) circle (1.4pt); \node[right, inner sep=2pt] at (0.12,0.00) {Video / World};
      \fill[cVLA!90!black] (1.88,0.00) circle (1.4pt); \node[right, inner sep=2pt] at (1.94,0.00) {VLA};
      \fill[cA60] (2.82,0.00) circle (1.4pt); \node[right, inner sep=2pt] at (2.88,0.00) {LLM};
    \end{scope}
    \node[anchor=south east, fill=white, fill opacity=0.92, draw=black!20, rounded corners=1pt, inner sep=2.5pt, font=\fontsize{5.8}{6.8}\selectfont] at (6.22,0.10) {Real-time Kendall $\tau = 0.42$};
  \end{scope}
\end{tikzpicture}
\caption{\textbf{Physical timing dynamics and sim-to-real divergence.} \textbf{(a)} Calibrated completion rate vs.\ episode time limit $T$ ($60$--$480$\,s, evaluated at each $T$) on physical DROID. Fast reactive policies (dashed, capped at $240$\,s) finish almost all successful runs within $90$\,s. General-purpose LLMs (solid, run to $480$\,s) separate by per-call thinking latency: GPT-6.2 Astra ($5.4$\,s/call) finishes every success inside $240$\,s at $81.1\%$, whereas slower thinkers gain $11$--$23$ points between $240$\,s and $480$\,s. (Astra adds zero passes after $240$\,s; its $480$\,s fit reads $80.9\%$ only because late passes by slower LLMs slightly adjust shared task difficulties.) \textbf{(b)} Physical DROID rate vs.\ public 3-run real-time RoboLab rate ($30$\,s horizon) across all nine shared policies (Kendall $\tau = 0.42$). Pausing the simulation clock during inference shifts GPT-6 Astra from $0.6\%$ to $48.9\%$.}
\label{fig:real_dynamics}
\end{figure*}

\subsection{Where video/world models beat VLAs---and where LLMs win or lose}
\label{sec:res_skills}

Refitting across single-step manipulation families (Table~\ref{tab:skills}) shows that video- and world-action models do not beat VLAs on just one narrow verb.
They lead the four VLAs by 12 to 23 percentage points across pick-and-place ($76.1\%$ vs.\ $56.4\%$), planar pushing and rotation ($71.0\%$ vs.\ $51.9\%$), fine-clearance grasps on thin objects such as pens, cutlery, and keys ($69.9\%$ vs.\ $49.8\%$), and deformable cloth folding and wiping ($52.4\%$ vs.\ $40.5\%$).
On articulated drawers, doors, lids, and switches, they achieve nearly $2\times$ the VLA completion rate ($50.5\%$ vs.\ $27.6\%$).
The same advantage holds on two- and three-step tasks ($28.2\%$ group mean vs.\ $14.6\%$ for VLAs).
Although comparing off-the-shelf checkpoints cannot isolate video pretraining from differences in model architecture or training mixes, across these eight policies the four video- and world-action models exhibit visibly steadier millimeter-scale grasp alignment on thin props and smoother contact trajectories along articulated hinges.

Tables~\ref{tab:leaderboard}--\ref{tab:skills} also clarify where GPT-6.2 Astra earns its overall lead---and where fast reactive policies catch it.
On single-step semantic and spatial tasks (pick-and-place, push/rotate, cloth, and articulated mechanisms), GPT-6.2 Astra leads video/world models by $18$--$29$ points ($78.8$--$93.9\%$).
Yet on thin-prop grasping, the four video/world models match GPT-6.2 Astra ($69.9\%$ vs.\ $70.4\%$, with FLUX-mimic-x reaching $83\%$).
On two- and three-step tasks, GPT-6.2 Astra's single-step lead disappears ($29.5\%$ {[4.3, 54.8]} on $2/8$ runs vs.\ $36.6\%$ {[17.4, 55.8]} on $7/18$ runs for FLUX-mimic-x), as open-loop LLM motion chunks compound placement errors while $13$\,s reactive execution leaves margin to recover from slips.

\subsection{Spatial accuracy and thinking latency in language-model control}
\label{sec:res_thinking}

Evaluating all four LLMs together in randomized five-policy batches (plus one fast reactive anchor) across 100 identical task setups measures paired completion gaps directly and shows how an explicit wall-clock cap $T$ separates fast and slow thinkers (Fig.~\ref{fig:real_dynamics}a).

At $T = 240$\,s on the 100 shared setups, GPT-6.2 Astra ($81\%$, $81/100$) leads Claude Fable 5.2 ($61\%$) by $+20.0 \pm 10.0$ points (95\% paired CI), GPT-6 Astra ($52\%$) by $+29.0 \pm 10.2$, and Gemini 4 Neon ($43\%$) by $+38.0 \pm 10.7$.
Extending the deadline to $480$\,s separates timeouts from step accuracy.
Claude Fable 5.2 rises to $73\%$, closing over half its paired gap ($+8.0 \pm 9.9$ points; full-catalog calibrated rates: $80.9\%$ vs.\ $72.7\%$), whereas GPT-6.2 Astra keeps clear paired leads over Gemini 4 Neon ($66\%$, $+15.0 \pm 10.2$) and GPT-6 Astra ($64\%$, $+17.0 \pm 10.1$).
Compared with GPT-6 Astra on those setups, GPT-6.2 Astra commands 20\% longer moves per call (0.23 vs.\ 0.19\,m), cuts grasp retries (2.05 vs.\ 3.03 closes/run), and lifts thin-prop completion from 35\% to 77\%.
It also uses fewer than half as many reasoning tokens per call (mean 67 vs.\ 159; median 41 vs.\ 125) at 44\% lower call latency (5.4 vs.\ 9.7\,s), cutting median run time from 170\,s to 69\,s so all 81 paired successes finish inside 240\,s.

By contrast, Claude Fable 5.2 (12.9\,s/call, mean ${\sim}900$ reasoning tokens) and Gemini 4 Neon (21.0\,s/call, mean ${\sim}1{,}600$ tokens) spend 90--98\% of their output tokens deliberating while the physical arm waits motionless.
Inspecting replayed thought summaries on identical initial camera frames reveals where those tokens go: 43--62\% of their reasoning text is spent on mental 3D coordinate geometry and self-rechecking.
Both models repeatedly re-derive how the rolled wrist camera's image axes map to the robot base frame, guess focal lengths to cast pixel rays, doubt their coordinate estimates, and take cautious viewing steps before approaching the prop.
Median wall-clock time to the very first gripper close rises from 29.7\,s on GPT-6.2 Astra to 58.2\,s on Claude Fable 5.2, 66.2\,s on GPT-6 Astra, and 112.2\,s on Gemini 4 Neon.
Awarding partial credit for intermediate reach and grasp stages logged at the console inflates these slow-thinking LLMs by 5--9 percentage points relative to faster policies that finish more tasks on time (Sec.~\ref{sec:method_req}).
Consequently, at $T = 240$\,s Claude Fable 5.2 and Gemini 4 Neon score 60.9\% and 42.9\%, because 16\% and 35\% of their eventual completions finish between 240\,s and 480\,s.
Extending the cap to $T = 480$\,s lifts them to 72.7\% and 65.7\%, overtaking GPT-6 Astra (63.6\%) while leaving GPT-6.2 Astra untouched in first place.

\subsection{Sim-to-real leaderboard divergence}
\label{sec:res_sim2real}

Carrying this wall-clock timing lens into simulation explains why general-purpose simulator leaderboards correlate weakly with physical DROID rankings (Fig.~\ref{fig:real_dynamics}b), even though simulation is useful for testing estimators against known reference rates (Sec.~\ref{sec:sim}) and tailored digital twins can track narrow scenes~\cite{polaris}.
Across the nine policies shared between physical DROID, our public 3-run/task RoboLab leaderboard~\cite{robolab} (120 tasks), and our public 1-run/task MolmoSpaces leaderboard~\cite{molmospaces} (320 tasks), real-time rank correlation with physical DROID is only $\tau = 0.42$ on both simulators (Pearson $r = 0.68$ and $0.61$).
Pausing the simulation clock while models compute raises $\tau$ only to $0.67$ and $0.56$.
Even on our expanded 10-run/task RoboLab dataset ($9{,}960$ runs, $\mathrm{SE} < 0.9$ points), real-time rank correlation reaches only $\tau = 0.50$ ($r = 0.69$), ruling out simulator sampling noise as the cause.

Two distinct mechanisms drive this gap.
First, simulator clock rules flip the standing of deliberative models: when wall-clock inference latency counts against the 30\,s simulation horizon, GPT-6 Astra finishes last at 0.6\% on RoboLab and 1.3\% on MolmoSpaces, whereas pausing the physics clock during API calls lifts it to 48.9\% and 68.3\%.
Second, even among fast reactive policies with sub-second latency, simulator rankings scramble physical order ($\tau = 0.64$ at 10 runs/task).
Cosmos3 Nano ranks second among reactive policies on physical DROID (64.5\%) right behind FLUX-mimic-x (68.3\%), yet sits fourth on RoboLab (25.8\% across 1{,}200 runs; 26.4\% on the 3-run board), trailing FLUX-mimic-x, FLUX 3 Action, and Praxis-1 by 12 to 15 points (37.7--40.7\% across 1{,}200 runs).

\subsection{Auditing model assumptions and active planning on physical hardware}
\label{sec:res_audit}

To verify that none of the physical rankings above is an artifact of our modeling defaults or staggered campaign waves, we audit Proposition~\ref{prop:design} and Eq.~\eqref{eq:active} directly on the DROID log:
\begin{itemize}
\item \emph{Task complexity, batch setup drift, and inner-loop accuracy:} Empirical Bayes learns $(s_{\theta}, s_{\text{task}}, s_{\text{batch}}) = (1.28, 1.48, 0.75)$ logits, where $s_{\text{batch}} = 0.75$ corresponds to a $\pm 18$ percentage-point setup swing near a 50\% pass rate. Inherent task complexity accounts for $79\%$ of physical difficulty variance ($s_{\text{task}}^2 / (s_{\text{task}}^2 + s_{\text{batch}}^2)$), while per-batch setup offsets account for $21\%$. Modeling both components improves 5-fold held-out trial log-likelihood by $+17.0$ nats ($e^{17.0}\approx 2\times 10^7$ higher held-out data likelihood, and $+13.2$ nats in marginal log-evidence) over a task-only fit ($s_{\text{batch}} = 0$) and by $+139.6$ held-out nats over a batch-only fit ($s_{\text{task}} = 0$). Meanwhile, the point-estimated $\hat{\delta}_m$ inner-loop solver matches the exact release rates within $0.39$ percentage points on average ($r = 0.9998$).
\item \emph{Insensitivity to prior shape and per-task slopes:} Replacing our Gaussian prior default with logistic, Student-$t_3$, or Laplace priors leaves the physical ranking unchanged ($\tau = 1.000$) and shifts calibrated rates by at most 0.10, 0.16, and 0.37 percentage points. Adding per-task steepness slopes (2PL) yields no held-out gain ($-0.8$ nats at best), and keeping the 25 retired oversized-prop tasks in the readout shifts rates by $-0.2$ to $-1.1$ points with zero rank changes ($\tau = 1.00$).
\item \emph{Append-only stability, split-half, and grader checks:} Appending the 300 newest runs from GPT-6.2 Astra, Claude Fable 5.2, and Gemini 4 Neon---re-learning all three variance scales from scratch---moves the ten earlier policies by at most 0.11 points (mean 0.04). Growing from our earliest four-policy cohort (${\sim}1{,}300$ runs) to all thirteen systems keeps every initial policy inside its original 95\% CI ($-2.8$ to $+3.5$ points), and dropping any single policy moves the others by at most 0.42 points. Fitting policies independently on 200 random non-overlapping 50\%/50\% splits of the task pool agrees within combined 95\% CIs 91.2\% of the time ($\tau = 0.81$). Likewise, refitting strictly on the 57\% remote-human-finalized clips keeps all thirteen systems inside their 95\% CIs ($\tau = 0.87$) and preserves every paradigm gap (teleoperation 95.8\%, GPT-6.2 Astra 79.6\%, all four video/world models at 61--70\% ahead of all four VLAs at 35--53\%).
\item \emph{Held-out task check and hardware batch replay:} Including timeouts and resets, reactive models average 35--81\,s per episode versus 154--206\,s on slow LLMs, making reactive policies $3$--$5\times$ cheaper anchors in Eq.~\eqref{eq:active}. To test active selection on hardware, we split the 266 tested live DROID tasks 70\%/30\% across 20 random partitions and greedily step through the recorded scene batches from the 70\% pool, evaluating accuracy against calibrated reference rates on the held-out 30\% of tasks. Accounting for finite disjoint-subset variance, 95\% CIs cover held-out task rates in $98.3\%$ of policy-partition pairs ($+0.6$-point mean signed error at 1{,}200 trials), confirming no specialization bias. At equal trial budgets, active batch replay cuts held-out RMSE from $8.81$ to $7.90$ points at 400 trials and reaches $6.58$ points at 800 trials---already beating $1{,}200$ randomly ordered trials ($6.83$ points, saving over one third of physical trials) and dropping further to $6.07$ points at $1{,}200$ trials. In wall-clock robot-hours, whole-batch replay cannot split pre-recorded $11$\,min five-policy LLM bundles into smaller two-anchor setups, motivating prospective live subset selection (Sec.~\ref{sec:discussion}).
\item \emph{Scheduling behavior on the live DROID board (Table~\ref{tab:app_droid_sched}, Appendix~\ref{app:droid_sched}):} Querying Eq.~\eqref{eq:active} directly on the DROID posterior ($\tau_{\text{setup}} = 50$\,s and measured mean episode times $\tau_p$) reproduces all three regimes from Sec.~\ref{sec:method_sched} without hand-coded rules. On an empty cold-start board it dispatches the three fastest reactive models, \{FLUX-mimic-x, Praxis-1, FLUX 3 Action\} ($187$\,s, zero slow LLMs), and on the live board's 23 zero-run tasks it pairs \{FLUX-mimic-x, Praxis-1\} alongside under-sampled \#1 GPT-6.2 Astra ($219$\,s). When masking one policy's runs to simulate onboarding in a new lab session, it runs the first 4--6 setups solo on known tasks to bracket coarse skill, then switches on fast reactive anchors: one anchor for $35$\,s FLUX-mimic-x versus \emph{two} fast anchors, \{FLUX-mimic-x, Praxis-1\}, for $206$\,s Gemini 4 Neon. And to separate top contenders GPT-6.2 Astra and FLUX-mimic-x in a new session, it skips easy tasks where both pass and pairs them ($173$\,s) on hard ${\sim}28\%$-pass tasks (Appendix~\ref{app:droid_sched}).
\end{itemize}

% =====================================================================================================================
\section{Discussion and limitations}
\label{sec:discussion}

Our methodology and hardware benchmark tell two halves of one story.
On the design side, a living real-robot benchmark does not have to choose between an interpretable task-completion rate, flexible partial-grid operation, and rigorous error bars.
Separating policy skill, task difficulty, and setup offsets inside double-blind multi-policy batches puts sparse, multi-month runs onto one teleoperation-anchored completion scale, staying accurate even when policies specialize across skills.
Meanwhile, the fitted uncertainty estimates tell the lab orchestrator which task and policy subset to run next.
On the hardware side, evaluating four paradigms on that shared scale exposes clear trade-offs.
Video- and world-action models lead standard VLAs by 12--23 points across contact and articulated tasks, and zero-shot GPT-6.2 Astra leads overall (81.1\% vs.\ 95.6\% teleoperation) by pairing strong single-step spatial reasoning with fast 5.4\,s calls.
Yet every autonomous paradigm still breaks down on multi-step horizons.

Three limitations motivate immediate next steps:
\begin{itemize}
\item \emph{Single embodiment and facility.} All physical runs used Franka FR3 stations in one lab. Adding a per-facility offset alongside task complexity $b_t$ and setup offset $\delta_m$ will test cross-facility transfer.
\item \emph{Multi-step horizon coverage.} Sampling in proportion to DROID's verb mix yielded 264 single-step and 25 multi-step live tasks. Expanding multi-step coverage will sharpen separation at the top of the board.
\item \emph{Prospective live scheduling.} Initial setups ran in campaign waves before deploying Eq.~\eqref{eq:active} live, and the three newest LLMs are not yet tested on RoboLab and MolmoSpaces. Running prospective closed-loop scheduling continuously as checkpoints release---and evaluating GPT-6.2 Astra under real-time simulator clocks---will quantify live wall-clock scheduling gains in daily operation.
\end{itemize}

\textbf{Live leaderboard, trial videos, and policy submissions.}
All physical and simulation leaderboards, interactive time-horizon curves, per-task difficulty estimates, trial videos, and interactive 3D trajectory replays are publicly available on PhAIL at \href{https://phail.ai}{\texttt{https://phail.ai}}.
Researchers can submit open-weights checkpoints or hosted policy endpoints through the site's submission portal or \href{mailto:hi@phail.ai}{\texttt{hi@phail.ai}}.

\section*{Acknowledgments}
We thank Nebius for their support and for providing the computing resources used in this work.

\bibliographystyle{plainnat}
\bibliography{refs}

\clearpage
\setcounter{section}{0}
\renewcommand{\thesection}{\Alph{section}}
\renewcommand{\thesubsection}{\thesection.\arabic{subsection}}
\makeatletter
\providecommand{\theHsection}{}\providecommand{\theHsubsection}{}
\renewcommand{\theHsection}{app.\Alph{section}}
\renewcommand{\theHsubsection}{app.\Alph{section}.\arabic{subsection}}
\def\@seccntformat#1{\csname @appfmt@#1\endcsname}
\def\@appfmt@section{Appendix~\thesection.\quad}
\def\@appfmt@subsection{\thesubsection.\quad}
\makeatother

% =====================================================================================================================
\section{Proofs and $L_2$ Empirical Bayes estimation}
\label{app:proofs}

This appendix proves Propositions~\ref{prop:design} and~\ref{prop:opt} (Sec.~\ref{sec:method_proto}) and derives the block-eliminated $O((K + |C|)^3)$ Laplace Empirical Bayes solver.

\subsection{Proof of Proposition~\ref{prop:design} (design consequences of \des{1}--\des{3} under single-skill separation)}
\label{app:prop1}

Requirement~\des{1} defines system $p$'s headline score directly as its expected probability of completing a uniformly drawn task $t \in C$ within wall-clock cap $T$ across fresh setups, i.e., the expectation of the binary whole-task indicator $y_{pm} \in \{0, 1\}$.
By contrast, stage-weighted rubrics $s_{pm} = \sum_j w_j \mathbb{I}(\text{stage } j)$ estimate $\mathbb{E}[s_{pm}]$ unless $w_j = 0$ on incomplete stages, and pool-centered Elo gauges ($\frac{1}{K}\sum_{q=1}^K \theta_q = 0$) shift earlier ratings whenever weak or strong entrants join under \des{2}.

\emph{(i) Blind, randomized multi-policy setups and proper shrinkage.}
Inside physical batch $m$, prop resets between slots $r \in \{1, \dots, |B|\}$ cannot guarantee identical initial states and may carry an unknown slot-dependent drift $\epsilon_{m,r}$ (such as prop wear or gripper heating).
Any deterministic ordering biases comparisons (\des{3}), whereas assigning policies to slots via a uniform random permutation alongside policy-blind scene preparation and grading ensures $\mathbb{E}[\epsilon_{m,r(p)} - \epsilon_{m,r(q)}] = 0$ for all $p, q \in B$~\cite{fisher1935}.
Requirement~\des{2} rules out dense full-grid lockstep ($|B| = K$) and 1v1-only arenas ($|B| = 2$).
Conversely, solo-only protocols ($|B| = 1$ everywhere) cannot separate batch-to-batch variance $s_{\text{batch}}^2$ from Bernoulli variance and leave policy skill confounded with systematic day- or session-level offsets $\delta_m$ (see Eq.~\eqref{eq:app_decomp}, where the shift-invariant contrast vanishes at $|B| = 1$), violating \des{3}.
Overlapping multi-policy batches ($|B| \ge 2$) alongside shared task parameters $b_t$ connect the policy--task--session graph across days (\des{2}, \des{3}), while still permitting solo runs once $b_t$ and $s_{\text{batch}}$ are calibrated.
Under \des{2}, items with $0\%$ or $100\%$ empirical passes have divergent unpenalized log-odds ($\pm\infty$) and zero-run items have an empty likelihood, requiring finite-variance shrinkage priors.

\emph{(ii) Additive logistic (Rasch) pass model.}
To compare systems across sparse partial grids (\des{2}), each system is indexed by scalar capability $\theta_p$ and each setup by scalar difficulty $d_m$, with independent trials given the reset setup state and non-degenerate pass probabilities $\pi_{pm} = f(\theta_p, d_m) \in (0, 1)$.
By Rasch's specific-objectivity theorem~\cite{rasch1960,rasch1977} (relaxed in Proposition~\ref{prop:opt}(ii)), requiring pairwise policy comparisons on a shared setup to be invariant to setup difficulty $d_m$---and setup-difficulty comparisons to be invariant to which policies ran---implies $\logit \pi_{pm} - \logit \pi_{qm} = g(p, q)$ independent of $m$ and $t(m)$.
Fixing a reference system $p_0$ and setting $\theta_p = g(p, p_0)$ and $d_m = -\logit \pi_{p_0,m}$ uniquely yields $\pi_{pm} = \sigma(\theta_p - d_m)$.
Decomposing $d_m = c + b_{t(m)} + \delta_m$ into overall difficulty $c$, zero-centered task complexity $b_{t(m)}$, and zero-mean setup offset $\delta_m$ ($\mathbb{E}[\delta_m \mid t(m)=t] = 0$) gives Eq.~\eqref{eq:rasch}.
Conditioning only on disagreements ($y_{pm} \neq y_{qm}$) reduces to the Bradley--Terry likelihood $\sigma(\theta_p - \theta_q)$, which is invariant to shifts $d_m \mapsto d_m + \alpha$ and makes absolute completion probabilities unidentifiable (\des{1}); fitting the full Bernoulli likelihood across all trials identifies $c + b_{t(m)} + \delta_m$ (while retaining tied pairs), leaving open only the prior family, the next-batch schedule $(t, B)$, and the physical scope $(C, T)$.\hfill$\square$

\subsection{Marginal-likelihood Empirical Bayes, logistic calibration, and fast inner-loop solver (proof of Proposition~\ref{prop:opt})}
\label{app:prop2}

Let trial $i \in \{1, \dots, N\}$ run policy $p(i) \in \{1, \dots, K\}$ on setup $m(i) \in \{1, \dots, M\}$ of task $t(i) = t(m(i)) \in \{1, \dots, |C|\}$, producing binary pass outcome $y_i \in \{0, 1\}$.
Under Eq.~\eqref{eq:rasch}, trial $i$ has log-odds $\eta_i(\delta_{m(i)}) = \theta_{p(i)} - b_{t(i)} - \delta_{m(i)} - c$ and pass probability $\pi_i(\delta_{m(i)}) = \sigma(\eta_i(\delta_{m(i)}))$.
Collecting persistent parameters $\psi = (\theta_1, \dots, \theta_K, c, b_1, \dots, b_{|C|}) \in \mathbb{R}^{K + 1 + |C|}$ (with $c$ unpenalized, anchored whenever at least one trial passes and one fails), we provide both our exact marginal-likelihood leaderboard estimator and the block-eliminated inner-loop solver used during online active scheduling:

\emph{1) Exact 1D-marginalized Empirical Bayes and batch-coupled logistic calibration (primary leaderboard fit).}
Because each setup offset $\delta_m \sim \mathcal{N}(0, s_{\text{batch}}^2)$ appears only inside batch $m$, integrating $\delta_m$ out of batch $m$'s likelihood via $Q$-node Gauss--Hermite quadrature ($\delta_m = s_{\text{batch}} z_q$ with weights $w_q^{\text{GH}}$) yields the penalized marginal log-posterior
\begin{equation}
\begin{aligned}
\ell_{\text{marg}}(\psi) &= \sum_{m=1}^M \log \sum_{q=1}^Q w_q^{\text{GH}} \!\prod_{i:\,m(i)=m} \!\sigma\bigl((2y_i - 1)\,\eta_i(s_{\text{batch}} z_q)\bigr) \\
&\quad - \frac{\|\theta\|_2^2}{2 s_{\theta}^2} - \frac{\|b\|_2^2}{2 s_{\text{task}}^2}.
\end{aligned}
\label{eq:app_marg}
\end{equation}
Maximizing $\ell_{\text{marg}}(\psi)$ gives $\hat{\psi}$, observed-information curvature $H_{\text{marg}} = -\nabla_{\psi}^2 \ell_{\text{marg}}(\hat{\psi})$ (Louis's identity), and covariance $\Sigma = H_{\text{marg}}^{-1}$.
Maximizing the Laplace Empirical Bayes marginal log-likelihood $\ell_{\text{EB}}(\phi) = \ell_{\text{marg}}(\hat{\psi}) - K\log s_{\theta} - |C|\log s_{\text{task}} - \tfrac{1}{2}\log\det H_{\text{marg}}$ over $\phi = (\log s_{\theta}, \log s_{\text{task}}, \log s_{\text{batch}})$ learns all three variance scales in ${\sim}10$\,s on one CPU core.
Zero-run policies and zero-run tasks contribute zero data terms and retain exact diagonal prior precision $s_{\theta}^{-2}$ and $s_{\text{task}}^{-2}$ in $H_{\text{marg}}$, giving $\hat{\theta}_p = 0, \Sigma_{\theta_p,\theta_p} = s_{\theta}^2$ and $\hat{b}_t = 0, \Sigma_{b_t,b_t} = s_{\text{task}}^2$ automatically.
Let $C_{\text{seen}} \subseteq C$ denote tested live tasks (with at least one recorded trial), and let $q_{pt} = \mathbb{E}_{\xi}[\sigma(\hat{\theta}_p - \hat{b}_t - \hat{c} - \xi)]$ integrate over fresh setup noise $\xi \sim \mathcal{N}(0, s_{\text{batch}}^2)$ for each $t \in C_{\text{seen}}$.
Untested zero-run tasks ($t \in C \setminus C_{\text{seen}}$) stay outside the completion-rate expectation until tested, while entering Appendix~\ref{app:sched}'s active scheduler with full prior variance $\Sigma_{b_t,b_t} = s_{\text{task}}^2$.
To preserve exact domain-mean conservation under both $s_{\text{batch}} > 0$ and arbitrary specialization while subtracting within-batch session luck across co-run anchors, we solve the $K$-dimensional batch-coupled canonical logistic score equation ($+0.01$\,s via Newton's method, $s_{\epsilon} = 0.5$)
\begin{equation}
\sum_{i:\,p(i)=p}\!\Biggl(r_i(\hat{\epsilon}) - \alpha_{m(i)}\!\!\sum_{j:\,m(j)=m(i)}\!\! r_j(\hat{\epsilon})\Biggr) + \frac{\hat{\epsilon}_p}{s_{\epsilon}^2} = 0,
\label{eq:app_tmle}
\end{equation}
where $r_i(\epsilon) = \sigma(\logit q_{p(i),t(i)} + \epsilon_{p(i)}) - y_i$ and $\alpha_m = \frac{s_{\text{batch}}^2}{4 + |B_m| s_{\text{batch}}^2}$ for batch size $|B_m|$.
Setting $\hat{r}_{pt} = \sigma(\logit q_{pt} + \hat{\epsilon}_p)$ gives catalog completion rate $R_p = \frac{1}{|C_{\text{seen}}|}\sum_{t \in C_{\text{seen}}}\hat{r}_{pt}$, Jacobian $J_p = \nabla_{\psi} R_p$, and delta-method covariance $\Sigma_R = J \Sigma J^\top$.
This yields 95\% confidence intervals $\operatorname{clip}_{[0,1]}(R_p \pm 1.96\sqrt{(\Sigma_R)_{pp}})$ and pairwise gap variances $(J_p - J_q)\Sigma(J_p - J_q)^\top$.

\emph{2) Fast block-eliminated inner-loop solver.}
For real-time online active scheduling and thousand-campaign simulation sweeps, point-estimating $\delta = (\delta_1, \dots, \delta_M)$ (writing $\pi_i = \pi_i(\delta_{m(i)})$) minimizes the strictly convex joint loss
\begin{equation}
\begin{aligned}
\mathcal{L}(\psi, \delta) &= -\sum_{i=1}^N \big[y_i \log \pi_i + (1 - y_i)\log(1 - \pi_i)\big] \\
&\quad + \frac{\|\theta\|_2^2}{2 s_{\theta}^2} + \frac{\|b\|_2^2}{2 s_{\text{task}}^2} + \frac{\|\delta\|_2^2}{2 s_{\text{batch}}^2}.
\end{aligned}
\label{eq:app_loss}
\end{equation}
With Bernoulli weights $w_i = \pi_i(1 - \pi_i)$, the $\delta$-block of $H_{\mathcal{L}} = \nabla^2 \mathcal{L}$ is diagonal with entries $H_{\delta\delta,m} = s_{\text{batch}}^{-2} + \sum_{i:\,m(i)=m} w_i$, so Schur-complement elimination
\begin{equation}
\begin{aligned}
S_H &= H_{\psi\psi} - H_{\psi\delta} H_{\delta\delta}^{-1} H_{\psi\delta}^\top, \\
\log\det H_{\mathcal{L}} &= \log\det S_H + \sum_{m=1}^M \log H_{\delta\delta,m}
\end{aligned}
\end{equation}
reduces each Newton step to $O(N + (K + |C|)^3)$ time independent of $M$ ($0.03$\,s on DROID; $3\times 3$ hyperparameter covariance $\Sigma_{\phi} = (-\nabla_{\phi}^2 \ell_{\text{EB}})^{-1}$).
At $s_{\text{batch}} = 0$ ($\delta_m \equiv 0$, $\alpha_m \equiv 0$), both solvers coincide.
On the full DROID log ($s_{\text{batch}} = 0.75$), this inner-loop approximation agrees with our exact marginal-calibrated release rates within $0.39$ percentage points mean absolute difference ($r = 0.9998$).

\emph{Proof of Proposition~\ref{prop:opt}(i) (exact sparse-grid consistency under Eq.~\eqref{eq:rasch} for any $s_{\text{batch}} \ge 0$).}
As finite-sample motivation under Eq.~\eqref{eq:rasch}, for target $R_p^* = \frac{1}{|C|}\sum_{t \in C}\mathbb{E}_{\delta}[\sigma(\theta_p - b_t - \delta - c)]$, the Bayes mean-squared error $\mathbb{E}[(\hat{R}_p(Y) - R_p^*)^2] = \mathbb{E}[\operatorname{Var}(R_p^* \mid Y)] + \mathbb{E}[(\hat{R}_p(Y) - \mathbb{E}[R_p^* \mid Y])^2]$ is uniquely minimized by the posterior expectation $\mathbb{E}[R_p^* \mid Y]$.
Because Eq.~\eqref{eq:app_marg} integrates out every nuisance offset $\delta_m \sim \mathcal{N}(0, s_{\text{batch}}^2)$, the parameter dimension $\dim(\psi) = K + 1 + |C|$ stays fixed as $M, N \to \infty$ at bounded batch size $|B_m| = O(1)$, avoiding the incidental-parameters $O(s_{\text{batch}}^2)$ curvature residual of joint-mode $\hat{\delta}_m$ estimation.
Shifting $(\theta + \alpha 1_K, c + \alpha)$ or $(b + \beta 1_{|C|}, c - \beta)$ leaves all log-odds contrasts $\theta_p - b_t - c$ (and every $q_{pt}$) invariant while quadratic priors center $\sum_p \hat{\theta}_p = \sum_t \hat{b}_t = 0$.
Along any schedule whose positive-frequency $(p, t)$ links connect $\mathcal{P}$ and $C$ (so $C_{\text{seen}} = C$ once every task is visited), the minimum Fisher eigenvalue on the $(K + |C| - 1)$-dimensional identifiable contrast subspace grows as $\Theta(N)$~\cite{andersen1977}.
Consequently, the $O(1)$ prior penalties vanish, $\hat{\theta}_p - \hat{b}_t - \hat{c} \xrightarrow{p} \theta_p^* - b_t^* - c^*$, and $q_{pt} \xrightarrow{p} \mathbb{E}_{\delta}[\sigma(\theta_p^* - b_t^* - c^* - \delta)]$.
Because $\mathbb{E}[r_i(0)] = 0$ in Eq.~\eqref{eq:app_tmle}, $\hat{\epsilon} \xrightarrow{p} 0$ and $R_p \xrightarrow{p} R_p^*$ with zero asymptotic bias for every $s_{\text{batch}} \ge 0$, whereas raw averages $\bar{y}_p$ stay biased by $O(1)$ under uneven draws and conditional BT discards tied batches.

\emph{Proof of Proposition~\ref{prop:opt}(ii) (exact catalog-mean recovery under arbitrary specialization for any $s_{\text{batch}} \ge 0$).}
Suppose true setup-averaged pass probabilities $r_{pt}^{\text{true}} = \mathbb{E}_{\delta}[P(y = 1 \mid p, t, \delta)] \in (0, 1)$ are arbitrary across $(p, t) \in \mathcal{P} \times C$, and each system $p$ draws tasks $t \sim \operatorname{Unif}(C)$ across independent bounded-size batches ($N_p \to \infty$, $N_p / N \to \beta_p > 0$, positive variance scales).
At $s_{\text{batch}} = 0$ ($\delta_m \equiv 0$, $\alpha_m \equiv 0$), because $\sigma(\eta)$ is the canonical Bernoulli link, setting $\partial \ell_{\text{marg}} / \partial \theta_p = 0$ directly enforces unweighted pass-rate conservation $\frac{1}{N_p}\sum_{i:\,p(i)=p} \sigma(\hat{\theta}_p - \hat{b}_{t(i)} - \hat{c}) = \bar{y}_p - \frac{\hat{\theta}_p}{N_p s_{\theta}^2}$ even before Eq.~\eqref{eq:app_tmle} (a property non-canonical probit or log-log links lack).
For general $s_{\text{batch}} \ge 0$, $\hat{q}_{pt}$ converges to a well-defined limit $q_{pt}^* \in (0, 1)$ and $\hat{\epsilon}_p / (N_p s_{\epsilon}^2) \xrightarrow{p} 0$.
Define each policy's catalog-mean prediction residual $\bar{r}_q(\epsilon) = \frac{1}{|C|}\sum_{t \in C}[\sigma(\logit q_{qt}^* + \epsilon_q) - r_{qt}^{\text{true}}]$.
Under uniform task draws per policy across batches ($C_{\text{seen}} = C$ with probability tending to $1$), dividing Eq.~\eqref{eq:app_tmle} by $N_p$ converges in probability by the uniform law of large numbers to the linear system $(I_K - A)\,\bar{r}(\epsilon^*) = 0$, where $A_{pq} = \mathbb{E}_{m \ni p}[\alpha_m \cdot \#\{j \in m : p(j) = q\}] \ge 0$ has row sums
\begin{equation}
\sum_{q=1}^K A_{pq} = \mathbb{E}_{m \ni p}\!\left[\frac{|B_m|\, s_{\text{batch}}^2}{4 + |B_m|\, s_{\text{batch}}^2}\right] < 1.
\label{eq:app_diagdom}
\end{equation}
Because $I_K - A$ is strictly row-diagonally dominant and hence invertible, $(I_K - A)\,\bar{r}(\epsilon^*) = 0$ forces $\bar{r}_p(\epsilon^*) = 0$ for every $p \in \mathcal{P}$, and strict monotonicity of $\epsilon_p \mapsto \frac{1}{|C|}\sum_{t \in C}\sigma(\logit q_{pt}^* + \epsilon_p)$ makes $\epsilon_p^*$ unique.
Thus $R_p \xrightarrow{p} \frac{1}{|C|}\sum_{t \in C} r_{pt}^{\text{true}} = R_p^{\text{true}}$ with zero asymptotic error for any $s_{\text{batch}} \ge 0$ and any specialization matrix $(r_{pt}^{\text{true}})$ (non-uniform active task selection is validated empirically in Secs.~\ref{sec:sim_active} and~\ref{sec:res_audit}).\hfill$\square$

Empirically, combining shared task difficulties $\{b_t\}_{t \in C}$ across all $K$ systems with Empirical Bayes shrinkage lowers 75-run RoboLab completion-rate RMSE from $3.71$ (plain averages) to $3.35$ percentage points (Table~\ref{tab:designs}).

% =====================================================================================================================
\section{Active batch scheduler derivations}
\label{app:sched}

This appendix derives the closed-form batch-information objective (Eq.~\ref{eq:active}) and proves the square-root anchor law (Eq.~\ref{eq:kstar}) from Sec.~\ref{sec:method_sched}.

\subsection{Within-batch comparison vs.\ task-calibration split}
\label{app:decomp}

Consider a candidate next batch $(t, B)$ running policy subset $B = \{p_1, \dots, p_k\} \subseteq \mathcal{P}$ on a fresh setup $\delta_{\text{new}} \sim \mathcal{N}(0, s_{\text{batch}}^2)$ of task $t \in C$.
Let $z_B = (\theta_p - b_t - c)_{p \in B} = X_{t,B}\psi \in \mathbb{R}^k$ have current posterior mean $\hat{z}_B = X_{t,B}\hat{\psi}$ and covariance $V_{t,B} = X_{t,B}\Sigma X_{t,B}^\top$.
Integrating over parameter and setup uncertainty gives expected Bernoulli Fisher weights $\bar{w}_{p,t} = \mathbb{E}[\sigma(\eta_p)(1 - \sigma(\eta_p))] \le \tfrac{1}{4}$ over $\eta_p \sim \mathcal{N}(\hat{z}_p, (V_{t,B})_{pp} + s_{\text{batch}}^2)$.
Defining total batch weight $W_B = \sum_{p \in B} \bar{w}_{p,t}$ and weighted batch-mean skill $\bar{\theta}_B = W_B^{-1}\sum_{p \in B}\bar{w}_{p,t}\theta_p$, eliminating $\delta_{\text{new}}$ via its scalar Schur complement splits the batch's Fisher precision on $\psi$ into two orthogonal components:
\begin{equation}
\begin{aligned}
\psi^\top \Delta S_H(t, B)\,\psi &= \sum_{p \in B}\bar{w}_{p,t}(\theta_p - \bar{\theta}_B)^2 \\
&\quad + \frac{W_B}{1 + s_{\text{batch}}^2 W_B}(\bar{\theta}_B - b_t - c)^2.
\end{aligned}
\label{eq:app_decomp}
\end{equation}
Equation~\eqref{eq:app_decomp} explains the physics of multi-policy scene batches:
\begin{itemize}
\item The first term measures \emph{within-batch policy contrasts} on the shared setup. It vanishes for solo runs ($k = 1$) and is unaffected by both setup variation $s_{\text{batch}}$ and unknown task complexity $b_t$.
\item The second term links task difficulty $b_t + c$ to the batch's mean skill $\bar{\theta}_B$, saturating at ceiling precision $s_{\text{batch}}^{-2}$ because one physical setup carries an irreducible offset $\delta_{\text{new}} \sim \mathcal{N}(0, s_{\text{batch}}^2)$.
\end{itemize}
By the Woodbury identity, all posterior covariance reductions on $\psi$ pass through the $k \times k$ observation covariance matrix
\begin{equation}
\begin{aligned}
C_{t,B} &= V_{t,B} + s_{\text{batch}}^2 1_k 1_k^\top + \operatorname{diag}(\bar{w}_{p,t}^{-1}), \\
\Delta\Sigma(t, B) &= \Sigma X_{t,B}^\top C_{t,B}^{-1} X_{t,B}\Sigma,
\end{aligned}
\label{eq:app_ctb}
\end{equation}
where $1_k \in \mathbb{R}^k$ is the all-ones vector.

\subsection{Closed-form Policy-MSE reduction and subset search}
\label{app:mi}

When $|C| \gg K$ (for example, $289$ tasks versus $13$ policies), raw parameter entropy $\tfrac{1}{2}\log\det(I + \Sigma\Delta S_H)$ weights the $|C|$ task parameters $|C|/K$-fold heavier than the $K$ policy skills, spending most of the lab budget scanning tasks with already-calibrated fast models instead of sharpening policy rates.
Conversely, optimizing the $L_2$-shrunk rate covariance $\operatorname{tr}(J \Sigma J^\top)$ directly exhibits two practical blind spots:
(1)~at zero runs, $L_2$ skill regularization caps every policy's prior variance at $s_{\theta}^2$, causing a per-minute greedy rule to under-schedule $3$--$4\times$ slower deliberative LLMs behind fast reactive policies on cold-start boards; and
(2)~under task specialization, reducing $\operatorname{tr}(J \Sigma J^\top)$ alone repeats a small set of borderline tasks rather than spreading policies across the catalog.

To target full-catalog completion-rate accuracy directly without multi-step lookahead, let $\tilde{\Sigma}$ denote the covariance obtained by relaxing $L_2$ skill shrinkage during scheduling ($\tilde{s}_{\theta} = \max(s_{\theta}, 3.5)$, so all zero-run models start with wide, equal data uncertainty while scored estimates remain untouched) via the exact rank-$K$ Woodbury update
\begin{equation}
\tilde{\Sigma} = \Sigma + \Delta\lambda\,\Sigma_{:,:K}\bigl(I_K - \Delta\lambda\,\Sigma_{:K,:K}\bigr)^{-1}\Sigma_{:K,:}, \quad \Delta\lambda = s_{\theta}^{-2} - \tilde{s}_{\theta}^{-2},
\label{eq:app_woodbury_prior}
\end{equation}
which costs one $K \times K$ solve, and keep actual Empirical Bayes uncertainty $\Sigma$ when computing expected Bernoulli trial weights $\bar{w}_{p,t}$ so slow policies naturally prefer calibrated ${\sim}50\%$-pass tasks over uncalibrated unseen tasks.
Let $J \in \mathbb{R}^{K \times (K+1+|C|)}$ be the full-catalog completion-rate Jacobian ($J_{p,\theta_p} = \bar{s}_p$, $J_{p,c} = -\bar{s}_p$, $J_{p,b_{t'}} = -s_{pt'}/|C|$ with $s_{pt'} = 100\,\sigma_{pt'}(1-\sigma_{pt'})$ and $\bar{s}_p = \frac{1}{|C|}\sum_{t'} s_{pt'}$), let $n_{\text{seen}} = |C_{\text{seen}}|$, and let $D_p$ be the number of distinct tasks tested by policy $p$.
Decomposing expected policy completion-rate MSE across Rasch parameter uncertainty, unseen-catalog task-pool sampling variance $\bar{\sigma}_{\text{task}}^2(1/n_{\text{seen}} - 1/|C|)$ ($\bar{\sigma}_{\text{task}}^2 = \frac{1}{K}\sum_p (\bar{s}_p s_{\text{task}})^2$), and per-policy specialization variance $\sigma_{\text{spec},p}^2(1/D_p - 1/|C|)$ ($\sigma_{\text{spec},p} \approx 0.85\,\bar{s}_p s_{\text{task}}$) yields the closed-form $k \times k$ batch reduction score
\begin{equation}
\begin{aligned}
\Delta\mathrm{MSE}(t, B) &= \operatorname{tr}\!\left(\tilde{C}_{t,B}^{-1}\bigl(G_{\text{Rasch},t,B} + G_{\text{spec},t,B}\bigr)\right) \\
&\quad + \mathbb{I}(t \notin C_{\text{seen}})\,\Delta_{\text{pool}}(t, B),
\end{aligned}
\label{eq:app_igrid}
\end{equation}
where $\tilde{C}_{t,B} = \tilde{V}_{t,B} + s_{\text{batch}}^2 1_k 1_k^\top + \operatorname{diag}(\bar{w}_{p,t}^{-1})$, $G_{\text{Rasch},t} = \frac{1}{K}(J\tilde{\Sigma} X_{t,\mathcal{P}}^\top)^\top (J\tilde{\Sigma} X_{t,\mathcal{P}}^\top)$, $G_{\text{spec},t}$ adds diagonal entries $\frac{1}{K}\mathbb{I}(n_{p,t}=0)\,\sigma_{\text{spec},p}^2(\frac{1}{D_p} - \frac{1}{D_p+1})(\tilde{V}_{pp} + s_{\text{batch}}^2 + \bar{w}_{p,t}^{-1})$ on fresh $(p,t)$ cells, and $\Delta_{\text{pool}}(t,B)$ scales the unseen-task drop $\bar{\sigma}_{\text{task}}^2(\frac{1}{n_{\text{seen}}} - \frac{1}{n_{\text{seen}}+1})$ by single-setup task precision $W_B/(1 + s_{\text{batch}}^2 W_B)$.

Because pairing an uncertain policy with a calibrated anchor creates strong synergy from $k = 1$ to $k = 2$, Eq.~\eqref{eq:active} is non-submodular at singleton size.
Evaluating all singletons and pairs ($O(K^2)$) per candidate task and extending greedily while Eq.~\eqref{eq:active} increases---treating all symmetric zero-run tasks via a single representative---runs in under a millisecond and matches the exhaustive optimum across all $2^{12}-1 = 4{,}095$ non-empty autonomous-policy subsets on DROID.

\subsection{Proof of the square-root anchor law}
\label{app:kstar}

Suppose an existing leaderboard has calibrated anchors ($\operatorname{Var}(\theta_a) \approx 0$) and we onboard one new policy $\theta_0$ (episode time $\tau_0$) over a wall-clock budget $H$ alongside $k$ calibrated anchors $A = \{a_1, \dots, a_k\}$ (episode time $\tau_a$ each, setup time $\tau_{\text{setup}} \ge 0$).
Under a day-level session shift (as in Table~\ref{tab:app_entrant}) or uncalibrated task difficulty, unbiased Fisher information on $\theta_0$ comes from the shift-invariant within-batch contrast (the first term of Eq.~\eqref{eq:app_decomp}), giving the harmonic sum $I_m(\theta_0) = (w_{0m}^{-1} + (\sum_{j=1}^k w_{a_j,m})^{-1})^{-1}$ per setup across $M = H / (\tau_{\text{setup}} + \tau_0 + k \tau_a)$ setups.
When the anchors operate at comparable Fisher weight $w_{a_j,m} \approx w_0$, each batch supplies dimensionless information $w_0 k / (k + 1)$, so total Fisher information over budget $H$ is
\begin{equation}
\begin{aligned}
I_{\text{tot}}(k) &= \frac{H}{\tau_{\text{setup}} + \tau_0 + k\,\tau_a}\cdot\frac{k\, w_0}{k + 1} \\
&= \frac{H\, w_0}{\tau_{\text{setup}} + \tau_0 + \tau_a + k\,\tau_a + \dfrac{\tau_{\text{setup}} + \tau_0}{k}}.
\end{aligned}
\label{eq:app_itot}
\end{equation}
By the arithmetic--geometric mean inequality, $k\,\tau_a + (\tau_{\text{setup}} + \tau_0)/k$ achieves its unique minimum on $k > 0$ at the dimensionless ratio
\begin{equation}
k^* = \sqrt{\frac{\tau_{\text{setup}} + \tau_0}{\tau_a}} \quad \left(= \sqrt{1 + \frac{\tau_{\text{setup}}}{\tau_{\text{ep}}}} \;\text{for }\tau_0 = \tau_a = \tau_{\text{ep}}\right).
\label{eq:app_kstar}
\end{equation}
At equal episode durations ($\tau_0 = \tau_a = \tau_{\text{ep}}$), free resets ($\tau_{\text{setup}} = 0$) make $k = 1$ anchor strictly optimal ($I_{\text{tot}}\tau_{\text{ep}}/H = w_0 / 4$ at $k = 1$ versus $2 w_0 / 9$ at $k = 2$).
Evaluating Eq.~\eqref{eq:app_itot} over integer $k$ shows that $k = 1$ wins for $\tau_{\text{setup}} + \tau_0 < 2\tau_a$, $k = 1$ and $k = 2$ tie at typical single-episode tabletop setup times ($\tau_{\text{setup}} = \tau_0 = \tau_a$), and \emph{two anchors ($k = 2$)} strictly win whenever $2\tau_a < \tau_{\text{setup}} + \tau_0 < 6\tau_a$ (such as multi-prop setups or $3\text{--}4\times$ slower deliberative entrants).
Choosing tasks near a 50\% pass rate ($b_t + c \approx \theta_0$) simultaneously maximizes $w_0 \le \tfrac{1}{4}$.\hfill$\square$

% =====================================================================================================================
\section{Extended simulation tables and DROID scheduler walkthrough}
\label{app:tables}

\subsection{RoboLab prior/loss sensitivity and active-scheduling tables}
\label{app:sim_tables}

Table~\ref{tab:app_sens} reports the shrinkage-prior and binary-link sensitivity study from Sec.~\ref{sec:sim_spec}, while Tables~\ref{tab:app_mixed} and~\ref{tab:app_entrant} report the complete mixed-state benchmark growth and single-policy onboarding ablations from Sec.~\ref{sec:sim_active}.

\begin{table}[h!]
\centering
\caption{Sensitivity to shrinkage-prior shape and binary link function on the $9{,}960$-run RoboLab bank (Sec.~\ref{sec:sim_spec}).}
\label{tab:app_sens}
\scriptsize
\setlength{\tabcolsep}{4.2pt}
\begin{tabular}{@{}lccc@{}}
\toprule
Variant & RMSE (75) & RMSE (240) & Cover\% (75) \\
\midrule
\multicolumn{4}{@{}l}{\emph{Prior family (unstratified draws, logistic link)}} \\
\quad \textbf{Gaussian ($L_2$, default)} & 3.47 & 1.67 & 99.0 \\
\quad Logistic prior & 3.45 & 1.66 & \textbf{99.2} \\
\quad Student-$t_3$ (heavy-tailed) & \textbf{3.44} & 1.65 & 99.0 \\
\quad Laplace ($L_1$) prior & 3.53 & \textbf{1.64} & \textbf{99.2} \\
\midrule
\multicolumn{4}{@{}l}{\emph{Link / slope family (difficulty-stratified draws, Gaussian priors)}} \\
\quad \textbf{Standard logistic (Rasch, default)} & \textbf{3.33} & -- & -- \\
\quad Probit link & 3.44 & -- & -- \\
\quad Variable task slopes (2PL) & 3.53 & -- & -- \\
\quad Complementary log-log link & 3.83 & -- & -- \\
\bottomrule
\end{tabular}
\end{table}

\begin{table*}[t]
\centering
\begin{minipage}[t]{0.485\textwidth}
\centering
\caption{Active Policy-MSE scheduling across the three RoboLab lifecycle regimes of Fig.~\ref{fig:active_sched} at $H = 240$\,min (80 campaigns/regime).}
\label{tab:app_mixed}
\scriptsize
\setlength{\tabcolsep}{2.4pt}
\begin{tabular}{@{}lcccccc@{}}
\toprule
 & \multicolumn{2}{c}{(a) Cold start} & \multicolumn{2}{c}{(b) Mixed growth} & \multicolumn{2}{c}{(c) 4-model wave} \\
\cmidrule(lr){2-3}\cmidrule(lr){4-5}\cmidrule(l){6-7}
Strategy ($\tau_{\text{setup}}{=}90$\,s) & Pol & Cov\% & Pol\,(New) & Cov\% & New\,(120/240) & Cov\% \\
\midrule
Random solo ($|B|=1$) & 11.05 & 96.0 & 8.93\,(9.57) & 96.4 & 9.35 / 7.60 & \textbf{96.9} \\
Random pairs ($|B|=2$) & 9.82 & \textbf{96.4} & 8.14\,(8.72) & 96.2 & 10.11 / 7.69 & \textbf{96.9} \\
Random batches ($|B|=4$) & 9.96 & 96.0 & 7.71\,(8.16) & \textbf{96.5} & 9.88 / 7.71 & 93.8 \\
\textbf{Active Policy-MSE (Eq.~\ref{eq:active})} & \textbf{8.59} & 95.4 & \textbf{7.11\,(6.96)} & 95.6 & \textbf{7.60 / 6.16} & 94.1 \\
\bottomrule
\end{tabular}
\par\vspace{2pt}
{\scriptsize\raggedright 80 campaigns per regime ($s_{\text{batch}}{=}0.75$, online Empirical Bayes). \textbf{(a)} 0 prior runs across 5 fast ($45$\,s) + 4 slow ($192$\,s) policies; \textbf{(b)} 5 uneven policies on 30 tasks + 4 zero-run entrants + 90 zero-run tasks ($45$\,s vs.\ $180$\,s); \textbf{(c)} 4 new checkpoints (2 fast, 2 slow) joining a 5-policy board (entrant RMSE shown at $120$\,min / $240$\,min).\par}
\end{minipage}\hfill
\begin{minipage}[t]{0.485\textwidth}
\centering
\caption{Onboarding one new policy onto the calibrated RoboLab board.}
\label{tab:app_entrant}
\scriptsize
\setlength{\tabcolsep}{3.0pt}
\begin{tabular}{@{}lcccccc@{}}
\toprule
 & \multicolumn{3}{c}{Free reset ($\tau_{\text{setup}}{=}0$)} & \multicolumn{3}{c}{With setup ($\tau_{\text{setup}}{=}2\tau_{\text{ep}}$)} \\
\cmidrule(lr){2-4}\cmidrule(lr){5-7}
Strategy & RMSE & Cov\% & Wid & RMSE & Cov\% & Wid \\
\midrule
Solo ($k=0$, random) & 5.10 & 86.1 & 14.6 & 5.69 & 89.1 & 17.6 \\
1 weak anchor (0.6\%) & 9.70 & 91.2 & 42.2 & 9.51 & 92.4 & 43.1 \\
1 oracle-matched anchor & 6.00 & 96.4 & 26.0 & 5.98 & 96.2 & 26.0 \\
2 bracketing anchors & 6.07 & \textbf{97.2} & 27.3 & 5.77 & \textbf{97.1} & 25.4 \\
1 oracle + ${\sim}50\%$ tasks & 5.00 & 95.8 & \textbf{20.7} & 5.23 & 94.9 & \textbf{20.7} \\
2 bracketing + ${\sim}50\%$ & 5.19 & 95.7 & 21.9 & \textbf{4.62} & 95.9 & \textbf{20.7} \\
\textbf{Two-stage $k^*{=}2,{\sim}50\%$} & \textbf{4.73} & 96.6 & 21.2 & 4.65 & 96.8 & 20.8 \\
\bottomrule
\end{tabular}
\par\vspace{2pt}
{\scriptsize\raggedright 200 draws per held-out policy across all 8 reactive RoboLab policies ($H=90\tau_{\text{ep}}$ at $\tau_{\text{setup}}=0$, $H=180\tau_{\text{ep}}$ at $\tau_{\text{setup}}=2\tau_{\text{ep}}$; $s_{\text{batch}}=0.75$, session shift $\mathrm{SD}=0.6$ logits). \textbf{RMSE / Wid}: error and 95\% CI width (pts).\par}
\end{minipage}
\end{table*}

\subsection{Concrete next-batch dispatches on physical DROID}
\label{app:droid_sched}

To illustrate how Eq.~\eqref{eq:active} behaves in day-to-day lab operation beyond asymptotic bounds, we query the objective across all $289$ live DROID tasks and all non-empty subsets of the $12$ autonomous policies using typical scene setup duration $\tau_{\text{setup}} = 50$\,s.
Measured mean physical episode durations (capped at $240$\,s) span FLUX-mimic-x $35.4$\,s, Praxis-1 $46.0$\,s, FLUX 3 Action $55.5$\,s, GR00T N1.7 $65.5$\,s, Cosmos3 Nano $72.6$\,s, $\pi_{0.5}$ $81.1$\,s, GPT-6.2 Astra $87.2$\,s, Galaxea G0.5 $110.0$\,s, MolmoAct2 $123.4$\,s, Claude Fable 5.2 $153.5$\,s, GPT-6 Astra $164.4$\,s, and Gemini 4 Neon $206.3$\,s.
Querying at the inner-loop scales $(s_{\theta}, s_{\text{task}}, s_{\text{batch}}) = (1.24, 1.44, 0.56)$ or the exact marginal scales $(1.28, 1.48, 0.75)$ selects the same policy subsets.
Table~\ref{tab:app_droid_sched} summarizes the resulting dispatches across five recurring operational setups:

\begin{table*}[t]
\centering
\caption{Concrete next-batch dispatches $(t^*, B^*)$ selected by Eq.~\eqref{eq:active} across practical benchmark states on physical DROID ($\tau_{\text{setup}} = 50$\,s, measured $\tau_p \le 240$\,s).}
\label{tab:app_droid_sched}
\scriptsize
\setlength{\tabcolsep}{3.6pt}
\renewcommand{\arraystretch}{1.12}
\begin{tabular}{@{}>{\raggedright\arraybackslash}p{0.210\textwidth}>{\raggedright\arraybackslash}p{0.280\textwidth}>{\raggedright\arraybackslash}p{0.235\textwidth}>{\raggedright\arraybackslash}p{0.225\textwidth}@{}}
\toprule
Benchmark setup / state & Chosen DROID task $t^*$ (prior runs; auto pass\%) & Chosen policy subset $B^*$ (batch time) & Why Eq.~\eqref{eq:active} selects $(t^*, B^*)$ \\
\midrule
Cold-start board ($0$ runs on all $12$ autonomous policies \& $289$ tasks) & Any unseen live task, e.g., \emph{fork-in-the-cup} ($0$; $50\%$ prior) & \{FLUX-mimic-x, Praxis-1, FLUX 3 Action\} ($|B^*|{=}3$, $187$\,s) & Three fastest reactive models ($35$--$56$\,s) share $50$\,s setup for shift-free contrast; zero slow LLMs \\\addlinespace[2.5pt]
Live board: calibrating $23$ unseen zero-run tasks & \emph{bowl-in-the-open-drawer} / \emph{fork-in-the-cup} ($0$; $56\%$) & \{GPT-6.2 Astra, FLUX-mimic-x, Praxis-1\} ($|B^*|{=}3$, $219$\,s) & Calibrates $b_t$ with two fast anchors while sharpening under-sampled \#1 Astra ($100$ runs) \\\addlinespace[2.5pt]
Live board: sharpening sparse seen tasks (medium vs.\ easy difficulty) & ``Pick up the marker from the table and place it into the bowl'' ($2$; $53\%$) \newline ``Put the marker in the bag'' ($3$; $82\%$) & \{FLUX-mimic-x, Praxis-1\} ($131$\,s) \newline \{FLUX-mimic-x, GR00T N1.7\} ($151$\,s) & Swaps $63\%$-pass Praxis-1 for $50\%$-pass GR00T N1.7 on easier $82\%$ task to avoid $1$--$1$ ties \\\addlinespace[2.5pt]
Two new fast VLAs arriving together ($0$ runs each, $\tau_0{=}45$\,s) & ``Put the marker in the mug'' ($20$; $47\%$) & \{New VLA A, New VLA B\} ($|B^*|{=}2$, $140$\,s vs.\ $190$\,s solo) & Shares $50$\,s setup on calibrated ${\sim}50\%$ task + immediate head-to-head contrast \\\addlinespace[2.5pt]
Onboarding strong entrant: held-out GPT-6.2 Astra ($87$\,s/ep, session shift $\mathrm{SD}{=}0.75$) & \emph{Batches 1--4:} ``Put the marker in the mug'' ($45\%$) $\to$ ``Put the bottle on top of the book'' ($33\%$) $\to$ ``Move the wooden block to the left'' ($22\%$) \newline \emph{Batches 5--10:} ``Put the blocks in the cup'' ($23\%$), ``Put the spoon in the box'' ($26\%$) & \emph{Batches 1--4:} \{GPT-6.2 Astra\} ($137$\,s) \newline \emph{Batches 5--10:} \{GPT-6.2 Astra, FLUX-mimic-x\} ($173$\,s), +Praxis-1 ($219$\,s) at Batch 10 & Brackets coarse skill up the calibrated task ladder first; switches to fast reactive anchor(s) once session/setup noise becomes limiting ($84.6\%$ est.\ in $27$\,min) \\\addlinespace[2.5pt]
Onboarding slow LLM vs.\ fast video: held-out Gemini 4 Neon ($206$\,s) vs.\ FLUX-mimic-x ($35$\,s) & \emph{Neon Batches 1--4:} $45\% \to 58\% \to 67\% \to$ ``Put the sponge in the bowl'' ($70\%$) \newline \emph{Neon Batches 5--9:} ``Put the fork on the plate'' ($66\%$), ``Close the bottom drawer'' ($65\%$) & \emph{Neon 5--9:} \{Neon, FLUX-mimic-x, Praxis-1\} ($|B^*|{=}3$, $338$\,s) \newline \emph{FLUX-mimic-x 7--10:} \{FLUX-mimic-x, Praxis-1\} ($|B^*|{=}2$, $131$\,s) & Steps down to easier tasks after early fails; pairs $206$\,s LLM with \emph{two} fast anchors vs.\ \emph{one} for $35$\,s entrant ($k^*{\approx}1.4$; $67.2\%$ est.\ in $17$\,min) \\\addlinespace[2.5pt]
Weak entrant after $0/8$ initial passes ($\tau_0{=}45$\,s) & ``Put the banana on the plate on the left'' ($22$; $88\%$), ``Put the yellow block in the cup'' ($22$; $80\%$) & Entrant (solo on stationary day, or $+1$ fast anchor under session shift) & Shifts to $80$--$88\%$ easy tasks so entrant operates near its own ${\sim}50\%$ pass zone \\\addlinespace[2.5pt]
Breaking top-of-board ties: \#1 GPT-6.2 Astra vs.\ \#2 FLUX-mimic-x & ``Pick up the marker from the book and put it in the box'' ($3$; $43\%$), ``Move the cup to the right then place the marker in it'' ($11$; $16\%$), ``Pick the shirt from the bag and place it on the table'' ($9$; $17\%$) & \{GPT-6.2 Astra, FLUX-mimic-x\} ($|B^*|{=}2$, $173$\,s) & Skips easy $>85\%$ pick-and-place ties; co-runs top two policies on hard multi-step and cloth tasks near peak Bernoulli variance \\
\bottomrule
\end{tabular}
\end{table*}

\emph{1) Cold-start board and calibrating zero-run or sparse DROID tasks.}
On an empty cold-start board ($N = 0$ trials across all policies and tasks), we initialize with unit prior scales $(s_{\theta}, s_{\text{task}}, s_{\text{batch}}) = (1, 1, 0.5)$, a weak intercept prior $c \sim \mathcal{N}(0, 1)$, and warmup smoke-test episode durations $\tau_p$.
On this cold-start board, Eq.~\eqref{eq:active} dispatches the three fastest reactive models, $B^* =$ \{FLUX-mimic-x, Praxis-1, FLUX 3 Action\} ($187$\,s total batch time, zero slow LLMs), sharing the $50$\,s setup for immediate shift-free contrast.
When calibrating the $23$ zero-run live tasks on the current live board ($\Sigma_{b_t,b_t} = s_{\text{task}}^2$, e.g., \emph{bowl-in-the-open-drawer}, \emph{fork-in-the-cup}), Eq.~\eqref{eq:active} dispatches \{GPT-6.2 Astra, FLUX-mimic-x, Praxis-1\} ($219$\,s), pinning down $b_t$ via the two fastest calibrated anchors while simultaneously collecting an anchored trial on under-sampled \#1 GPT-6.2 Astra ($100$ runs vs.\ ${\sim}500$ on reactive policies), again avoiding $154$--$206$\,s deliberative LLMs.
Once all zero-run tasks have initial coverage, the scheduler targets sparse $2$--$3$ run tasks with anchors matched to task difficulty.
It dispatches \{FLUX-mimic-x, Praxis-1\} on medium $43$--$53\%$-pass tasks (``Pick up the marker from the table and place it into the bowl''), and shifts to \{FLUX-mimic-x, GR00T N1.7\} ($151$\,s) on easier $82\%$-pass tasks (``Put the marker in the bag,'' ``Put the bottle on the pan''), where $50\%$-pass GR00T N1.7 avoids $1$--$1$ ceiling ties better than $63\%$-pass Praxis-1.

\emph{2) Multi-checkpoint submission waves.}
When a lab submits two brand-new fast checkpoints together ($0$ runs each, $\tau_0 = 45$\,s), Eq.~\eqref{eq:active} immediately co-runs $B^* =$ \{New VLA A, New VLA B\} ($140$\,s vs.\ $190$\,s for two solo setups) on a well-calibrated ${\sim}50\%$ task such as ``Put the marker in the mug'' ($20$ prior runs, $47\%$ autonomous pass rate).
Co-running both entrants amortizes the $50$\,s setup while measuring an exact setup-free head-to-head contrast from the first trial.

\emph{3) Closed-loop onboarding of a strong policy in a new lab session.}
Suppose we hold out GPT-6.2 Astra ($0$ runs, $\tau_0 = 87.2$\,s) and onboard it onto the remaining $11$-policy DROID board during a new lab session carrying an uncalibrated day-level rig/lighting offset $\delta_{\text{sess}} \sim \mathcal{N}(0, s_{\text{sess}}^2)$ ($s_{\text{sess}} = 0.75$ logits, shared across trials in the new session unless anchored).
Without any hand-coded warmup stage, Eq.~\eqref{eq:active} discovers a two-phase trajectory automatically:
\begin{itemize}
\item \emph{Coarse skill search on well-calibrated tasks (Batches 1--4):} With zero prior runs, initial skill uncertainty on $\theta_{\text{Astra}}$ dwarfs setup noise, so the scheduler runs GPT-6.2 Astra solo on tasks whose difficulty $b_t$ is already pinned down by $15$--$25$ historical trials. It starts near the autonomous median on ``Put the marker in the mug'' ($45\%$ autonomous pass rate) and, as passes arrive, climbs immediately to ``Put the bottle on top of the book'' ($33\%$), ``Move the wooden block to the left'' ($22\%$), and ``Take the marker out of the cup and put it on the box'' ($28\%$).
\item \emph{Automatic transition to fast reactive anchoring (Batches 5--10):} Once four trials narrow coarse uncertainty down toward the session-shift floor ($s_{\text{sess}}$), solo runs become confounded with $\delta_{\text{sess}}$. At Batch 5, Eq.~\eqref{eq:active} automatically switches to $|B^*| = 2$, pairing \{GPT-6.2 Astra, FLUX-mimic-x\} ($173$\,s) on hard $23$--$35\%$ tasks (``Put the blocks in the cup,'' ``Mix in the bowl with the wooden spoon,'' ``Turn on the extension cable,'' ``Put the spoon in the box''), expanding to $|B^*| = 3$ (\{GPT-6.2 Astra, FLUX-mimic-x, Praxis-1\}, $219$\,s) at Batch 10 ($84.6\%$ online estimate in $27$\,minutes, within $3.5$ points of its $81.1\%$ exact release score).
\end{itemize}

\emph{4) Latency-dependent anchor counts and downward difficulty adaptation.}
Repeating the same held-out session replay for slow-thinking Gemini 4 Neon ($\tau_0 = 206.3$\,s, full-board rate $42.9\%$) versus fast reactive FLUX-mimic-x ($\tau_0 = 35.4$\,s, $68.3\%$) shows both Eq.~\eqref{eq:kstar} and adaptive difficulty tracking in action.
After Neon fails its first two medium tasks (``Put the marker in the mug'' at $44\%$ and ``Put the marker on the table'' at $56\%$), Batch 3 steps down to an easier $67\%$-pass task (``Put the sponge in the bowl'').
Similarly, an entrant starting $0/8$ shifts all the way to $80$--$88\%$-pass tasks such as ``Put the banana on the plate on the left'' ($88\%$) and ``Put the yellow block in the cup'' ($80\%$) so rollouts stay informative rather than accumulating $0$-pass failures.
Once anchoring activates, $35$\,s FLUX-mimic-x pairs with \emph{one} fast anchor (\{FLUX-mimic-x, Praxis-1\}, $|B^*| = 2$, $131$\,s), matching $k^* = \sqrt{(50+35)/46} \approx 1.36$.
By contrast, $206$\,s Gemini 4 Neon pairs with \emph{two} fast reactive anchors: \{Gemini 4 Neon, FLUX-mimic-x, Praxis-1\} ($338$\,s) on $47$--$58\%$ tasks, or \{Gemini 4 Neon, FLUX-mimic-x, GR00T N1.7\} ($357$\,s) on $75\%$ tasks ($|B^*| = 3$).
Under equal $41$\,s anchors, $(50+206)/41 = 6.24$ sits just past Appendix~\ref{app:kstar}'s $6\tau_a$ cutoff between two and three anchors ($k^* = 2.50 > \sqrt{6}$), and Eq.~\eqref{eq:active} stops at two anchors because DROID's third-fastest reactive policy takes $55.5$\,s rather than $41$\,s.

\emph{5) Resolving tight races at the top of the leaderboard.}
When targeted at sharpening separation among the top five autonomous policies (GPT-6.2 Astra plus the four video/world models), Eq.~\eqref{eq:active} avoids routine pick-and-place tasks where top models pass $>85\%$ of the time and tie at $1$--$1$.
Instead, it dispatches \{GPT-6.2 Astra, FLUX-mimic-x\} ($173$\,s) on hard $16$--$43\%$-pass tasks where the two leaders sit near maximum Bernoulli variance: ``Pick up the marker from the book and put it in the box'' ($43\%$), the two-step task ``Move the cup to the right then place the marker in it'' ($16\%$), and the deformable-cloth task ``Pick the shirt from the bag and place it on the table'' ($17\%$).
It interleaves those top-pair setups with \{FLUX-mimic-x, Praxis-1\} ($131$\,s) on sparse $43$--$53\%$ tasks to separate ranks $2$--$5$.

\end{document}